%% file: main.tex
\documentclass[10pt]{article}

\newif\iftwocol    \twocolfalse   
\newif\ifshowtodo  \showtodotrue  
\newif\ifanon      \anonfalse     

\usepackage[letterpaper, margin=1in]{geometry}
\usepackage[T1]{fontenc}
\usepackage{xcolor}
\definecolor{linkc}{HTML}{1F4E9A}
\IfFileExists{newtxtext.sty}{\usepackage{newtxtext, newtxmath}}{\usepackage{mathptmx}}
\usepackage[authoryear, round]{natbib}
\usepackage[colorlinks=true, citecolor=linkc, linkcolor=linkc, urlcolor=linkc]{hyperref}

\usepackage{microtype}
\usepackage[section]{placeins}
\usepackage{float}
\usepackage{amsmath}
\usepackage{booktabs}
\usepackage{multirow}
\usepackage{graphicx}
\usepackage{tikz}
\usepackage{pgfplots}
\usepgfplotslibrary{groupplots}
\pgfplotsset{compat=1.17}
\usepackage{caption}
\usepackage{enumitem}
\setlist{nosep, leftmargin=*}

\usepackage[skip=6pt plus 1pt, indent=0pt]{parskip}
\usepackage{titlesec}
\titlespacing*{\paragraph}{0pt}{1.5ex plus 0.5ex minus 0.2ex}{0.5em}

\input{macros}

\title{The Cost of Pruning Looped Language Models}
\ifanon
  \author{Anonymous authors}
\else
  \author{
    Aakash Kumar Nain\thanks{Lead and corresponding author.\protect\\\textbf{Code}\enspace\protect\url{https://github.com/wandb/looped_language_models}}\\
    \small CoreWeave \\
    \small \texttt{anain@coreweave.com}
    \and
    Ayush Thakur\\
    \small CoreWeave \\
    \small \texttt{aythakur@coreweave.com}
    \and
    Anmol Sharma\\
    \small CoreWeave \\
    \small \texttt{asharma@coreweave.com}
  }
\fi
\date{}

\begin{document}
\maketitle

\input{sections/abstract}
\input{sections/intro}
\input{sections/related}
\input{sections/setup}
\input{sections/results}
\input{sections/discussion}
\input{sections/conclusion}

\ifanon\else
\section*{Acknowledgements}
We thank our internal reviewer Yazhini Chitra Pradeep at CoreWeave for their careful reading of the paper and their helpful comments.

\bibliographystyle{plainnat}
\bibliography{references}

\clearpage
\appendix
\input{sections/appendix}

\end{document}

%% file: macros.tex
\definecolor{keepc}{HTML}{B4B2A9}
\definecolor{cutc}{HTML}{D85A30}
\definecolor{loopc}{HTML}{0F6E56}
\definecolor{bic}{HTML}{534AB7}
\definecolor{pplc}{HTML}{BA7517}
\definecolor{tayc}{HTML}{993556}
\tikzset{gone/.style={draw=gray!60, line width=0.2pt}, lab/.style={font=\scriptsize}}

\iftwocol
  \newenvironment{widefigure}{\begin{figure*}[t]}{\end{figure*}}
  \newenvironment{widetable}{\begin{table*}[t]}{\end{table*}}
\else
  \newenvironment{widefigure}{\begin{figure}[!tbp]}{\end{figure}}
  \newenvironment{widetable}{\begin{table}[!tbp]}{\end{table}}
\fi

\ifshowtodo
  \newcommand{\todo}[1]{{\color{red}[TODO: #1]}}
\else
  \newcommand{\todo}[1]{}
\fi

%% file: sections/abstract.tex
\begin{abstract}
Looped language models apply a shared block of layers several times, keeping parameter count small but increasing inference cost. Weight sharing allows two pruning options: running fewer loops (loop removal) or skipping layers in only some loops (layer pruning). We compare both without recovery training at equal saved computation (the share of skipped layer runs, each a single pass through one layer). Loop removal costs far less than layer pruning. We study two families trained to loop (Ouro-1.4B/2.6B and Huginn-0125) and Qwen3-4B/8B, both standard and with a loop added without training. We select layers to prune using fixed schedules and three criteria: block influence, perplexity (PPL), and Taylor+. At 25\% saved computation, loop removal lowers the mean score over seven benchmarks by 0.1 to 1.4 points, versus 14 to 42 points for layer pruning in almost all cases. The performance loss from layer pruning depends on which loops are pruned and whether the loop settles (each pass changing the state less than the last). In Ouro, whose loop does not settle, this loss accumulates across loops; in Huginn, whose loop settles, it comes mainly from pruning the final loops. The main exception follows this pattern: PPL pruning in Huginn loses almost nothing because it prunes only in early loops; at 50\% saved computation, its selections fill whole early loops, effectively reproducing loop removal. Models trained to loop are no more sensitive to layer pruning than standard models: at 25\% saved computation, the best criterion loses 17.8 to 19.3 points in both Ouro and standard Qwen3. Finally, we test post-pruning recovery with LoopCD, a contrastive decoding method that lets looped models match full-depth performance with fewer loops. It partly recovers the loss from loop removal in Ouro, but does not reduce the cost of layer pruning in any model.
\end{abstract}

%% file: sections/intro.tex
\section{Introduction}
\label{sec:intro}

Looped language models repeatedly apply a shared block of layers, an idea that goes back to Universal Transformers~\citep{dehghani2019universal}. Within the block, layers run in sequence, and the output becomes the input to the next pass. We refer to each pass as a loop. Ouro applies its entire layer stack four times~\citep{zhu2025ouro}, while Huginn applies a four-layer core 32 times between a two-layer prelude and a two-layer coda, each of which runs once~\citep{geiping2025huginn}. Parameter sharing keeps the parameter count small, but each loop requires a full pass through the block. A looped model with $R$ loops therefore has roughly $R$ times the inference cost of a model with the same number of unique layers.

\begin{figure}[t]
\centering
\resizebox{0.7\linewidth}{!}{\includegraphics{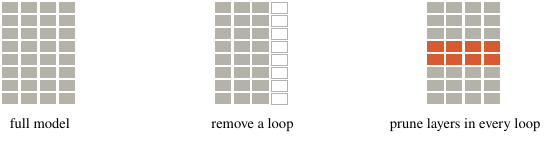}}
\caption{A looped model with 8 layers (rows) applies its stack 4 times (columns). Each column represents one loop through all 8 layers, using the output of the preceding loop as input. The two pruning strategies each remove a quarter of the computation. Gray cells indicate layers that run, orange cells indicate layers skipped in a particular loop, and empty columns indicate loops that do not run.}
\label{fig:schematic}
\end{figure}

Pruning is a common approach to reducing the inference cost of a trained model. In standard models, layer pruning, also called depth pruning, removes entire layers, reducing both model size and computation per token~\citep{men2024shortgpt,kim2024shortened,song2024sleb}. Further training often recovers part of the resulting performance loss~\citep{kim2024shortened}.

Looped models can be pruned by reducing the number of loops or removing layers from individual loops. Ouro and Huginn support readout after any loop, and running fewer loops has been shown to incur little performance loss on many tasks~\citep{zhu2025ouro,geiping2025huginn}. Layer pruning allows a different choice: each layer in the shared block runs once per loop, so it can be removed from some loops and retained in others. An $L$-layer block applied $R$ times therefore provides $L \cdot R$ (layer, loop) pairs to select for pruning, rather than $L$ layers. We quantify the performance cost of these two strategies at matched computational savings and examine whether selecting individual pairs offers an advantage over removing entire loops.

We measure the reduction in computation as the proportion of layer runs removed, where one layer run is one pass through one layer. Figure~\ref{fig:schematic} illustrates both strategies. We evaluate two model families trained to loop: Ouro (Ouro-1.4B and Ouro-2.6B) and Huginn (Huginn-0125). As controls, we use standard Qwen3-4B and Qwen3-8B and versions of these models with a loop added without training. For the looped versions, we follow the Looped-Qwen3 setup of \citet{liu2026loopcd}, which builds on training-free looping~\citep{chen2026trainingfree}. We select layers for pruning using fixed schedules and three criteria from the layer-pruning literature: block influence (BI)~\citep{men2024shortgpt}, perplexity (PPL) and Taylor+~\citep{kim2024shortened}. We perform no recovery training. We also evaluate LoopCD~\citep{liu2026loopcd}, a contrastive decoding method that allows a looped model to match its full-depth performance while running fewer loops. To test whether LoopCD can recover performance after pruning, we apply it to every schedule with at least two loops.

Our main findings are:

\begin{enumerate}
\item \textbf{Loop removal incurs substantially smaller performance losses than layer pruning.} In Ouro and Huginn, retaining three quarters of the loops reduces the mean score across seven benchmarks by 0.1 to 1.4 points. Layer pruning at the same computational savings reduces it by 14 to 42 points in almost all cases. Both exceptions occur in Huginn: the PPL criterion and a fixed schedule that removes two core layers only from the middle loops. Both leave the final loops intact (Section~\ref{sec:loops-vs-layers}). In Ouro, removing only 10\% of the layer runs incurs a loss of 3.5 to 8.8 points, exceeding the loss from removing an entire loop, which saves 25\% of the computation.

\item \textbf{The performance loss from layer pruning depends on whether the loop settles.} A loop settles when each successive pass changes the state less than the preceding pass. In such a loop, subsequent intact loops can likely correct an earlier error. \citet{kolawole2026tilted} show that Huginn's loop settles whereas Ouro's does not, and that running a few final loops at full precision recovers a quantized model whose loop settles. We observe a corresponding difference under layer pruning. In Ouro, pruning the same layers across all four loops incurs a larger loss than the sum of the losses from pruning each loop individually. In Huginn, nearly all the performance loss comes from pruning the last eight of the 32 loops.

\item \textbf{In Huginn, the best layer-pruning criterion approximates loop removal.} PPL reduces the mean score by only 0.21 points when half of the computation is removed. The selected pairs cover entire early loops, producing a schedule close to loop removal. BI consistently selects pairs in late loops and incurs a loss of 15.23 points when only 10\% of the computation is removed.

\item \textbf{Models trained to loop are not more sensitive to layer pruning than standard models.} We expected looped models to be more sensitive because a pruned layer can be absent from every loop. However, when a quarter of the computation is removed, the best layer-pruning criterion produces similar losses in Ouro and standard Qwen3 (17.8 to 19.3 points). Ouro and Huginn additionally allow the same computational savings through loop removal, which incurs losses of only 0.1 to 1.4 points.

\item \textbf{LoopCD does not recover the loss from layer pruning.} LoopCD partially recovers the performance loss from loop removal in Ouro, but it does not recover the loss from layer
pruning in any model. It also increases perplexity in Ouro-1.4B and Huginn.
\end{enumerate}

%% file: sections/related.tex
\section{Related Work}
\label{sec:related}

\paragraph{Layer pruning.} Many layers of a trained language model can be removed with only a modest loss in performance. ShortGPT ranks layers by block influence (BI)~\citep{men2024shortgpt}. Shortened LLaMA ranks layers by calibration perplexity (PPL) after each candidate removal or by a Taylor estimate of the change in loss (Taylor+), and recovers performance through LoRA or continued pretraining~\citep{kim2024shortened}. SLEB re-ranks layers after each removal~\citep{song2024sleb}, while LLM-Pruner removes structures within layers~\citep{ma2023llmpruner}. \citet{gromov2024unreasonable} find that MMLU scores remain stable until a model-dependent proportion of layers has been removed, then decline sharply. \citet{sun2025painters} show that the middle layers of a pretrained transformer share a representation space and can be skipped or reordered with modest performance loss, whereas the first and last layers cannot. \citet{jaiswal2024compressing} report that pruning can preserve perplexity while reducing performance on knowledge-heavy tasks. These studies consider standard models, in which each layer is applied once.

\paragraph{Looped language models.} Weight sharing across depth in Transformers goes back to Universal Transformers~\citep{dehghani2019universal}, and \citet{saunshi2025reasoning} study the reasoning capabilities of looped transformers. Recent looped language models incorporate looping from the start of training. Ouro repeatedly applies its entire layer stack and learns an exit gate, a small head that predicts after each loop whether the model can stop~\citep{zhu2025ouro}. Huginn repeatedly applies a core block from a random initial state, using a random number of loops during training and no exit loss~\citep{geiping2025huginn}. Parcae studies how to train stable looped models and how they scale~\citep{prairie2026parcae}. Other approaches introduce loops into models trained without them. Retrofitted recurrence adds a loop and then continues training~\citep{mcleish2025retrofitted}, while training-free looping repeatedly applies a middle block of a frozen model~\citep{chen2026trainingfree}.

\paragraph{Adaptive depth.} Early-exit methods terminate the forward pass at an intermediate layer when the model is sufficiently confident and produce a prediction from that layer~\citep{schuster2022confident,elhoushi2024layerskip}. Adaptive computation learns how much depth to use for each token~\citep{graves2016adaptive,bae2025mixture}. In looped models, depth is controlled by the number of loops. Running fewer loops has been shown to incur little performance loss, and early-exit methods for looped models use this flexibility at inference~\citep{zhu2025ouro,geiping2025huginn,schwethelm2026depth}. However, \citet{azizi2026fewer} show that reducing the number of loops weakens refusal behaviour. In standard models, CoLa~\citep{li2025cola} and Dr.LLM~\citep{heakl2025drllm} select which layers to skip or repeat for each input.

\paragraph{Decoding with earlier loops.} Contrastive decoding uses a weaker model to guide the predictions of a stronger model~\citep{li2023contrastive}, while DoLa contrasts predictions from a late layer with those from an earlier layer of the same model~\citep{chuang2024dola}. LoopCD applies this approach to looped models, using an earlier loop as the weaker reference~\citep{liu2026loopcd}. The authors report that this guidance allows a looped model to match its unguided performance at full depth while running only half of its loops. We evaluate LoopCD after both loop removal and layer pruning.

\paragraph{Compressing looped models.} LoopQ quantizes recursive transformers~\citep{fang2026loopq}, and \citet{ingolfsson2026quantizing} study quantized recursive reasoners. The closest work to ours is that of \citet{kolawole2026tilted}, who show that quantization error does not accumulate across loops when the loop settles, and that and that running a few final loops at full precision recovers a collapsed model. Huginn's loop settles whereas Ouro's does not, so their account provides no corresponding guarantee for Ouro. We study layer pruning rather than quantization and observe a corresponding difference between Huginn and Ouro (Section~\ref{sec:where}).

To our knowledge, no prior work compares loop removal with layer pruning in looped models at matched reductions in computation, reports which (layer, loop) pairs standard layer-pruning criteria select, or compares the performance cost of layer pruning between looped and standard models at matched computational savings.

%% file: sections/setup.tex
\section{Setup}
\label{sec:setup}

\subsection{Models}

\textbf{Ouro}~\citep{zhu2025ouro} applies its entire layer stack four times. It is trained with a language-modelling loss after each loop, weighted by its exit gate, allowing predictions to be read out after any loop. \textbf{Huginn}~\citep{geiping2025huginn} consists of two prelude layers, a four-layer core applied repeatedly, and two coda layers. At each loop, a linear adapter $A$ combines the previous state $s_{k-1}$ with the prelude output $e$, and the core computes the next state as $s_k = \mathrm{core}(A[s_{k-1}; e])$. The initial state $s_0$ is random noise. Huginn is trained with a random number of loops and can also stop after any loop, but it uses neither an exit gate nor an exit loss. We use the default configuration of 32 loops. We sample $s_0$ once per question from a seed derived from the benchmark name and the question index, so all answer options of a question share the same initial noise, and every run uses the same noise for that question. We draw the noise in FP32 on the CPU.

\textbf{Looped Qwen3} serves as a control in which the loop is introduced without training. We apply the Looped-Qwen3 setup of \citet{liu2026loopcd}, which follows training-free looping~\citep{chen2026trainingfree}, to the base checkpoints of Qwen3-4B and Qwen3-8B~\citep{yang2025qwen3}. The model applies layers 1--15 once, then repeats layers 16--19 as a block $g$ for eight damped steps, $u \leftarrow u + \alpha\,(g(u) - u)$ with $\alpha = 1/8$. Each step moves the state one eighth of the way towards the block's output. The model then applies layers 20--36 once. A single step with $\alpha = 1$ exactly reproduces the standard model. Adding the loop changes the mean score by less than 1 point (Table~\ref{tab:models}).

\textbf{Standard Qwen3-4B and Qwen3-8B} use the same checkpoints without the loop.

\subsection{Pruning}

In looped models, we restrict pruning to the repeated block: the entire layer stack in Ouro, the core in Huginn, and layers 16--19 in looped Qwen. In standard Qwen, all layers are eligible for pruning. We treat each (layer, loop) pair as a separate unit. Removing a pair passes its input unchanged through the residual connection, while the rest of the loop, including Huginn's adapter, remains active. For loop removal, we stop early and read out the last completed loop. We do not use Ouro's exit gate at inference, so every token runs the same number of loops.

We measure the reduction in computation as the proportion of layer runs removed from the part of the model eligible for pruning. In Ouro, this includes the entire model. In Huginn, it includes 128 of the 132 layer runs, so the proportion is nearly the same whether measured over the core or the whole model. All layers that we prune in a model have the same width, so each removed layer run saves the same computation. Both strategies skip whole layer calls, and every token follows the same schedule. We therefore use removed layer runs as a hardware-independent measure of savings and do not report wall-clock times, which depend on the hardware and the inference stack. We perform no recovery training on any pruned model.

\paragraph{Schedules.} Let $R$ denote the number of loops in the full model: 4 for Ouro, 32 for Huginn and 8 for looped Qwen. We compare three types of pruning schedules. \emph{Loop removal} retains the first few loops and removes the rest. We retain 3, 2 and 1 loops in Ouro, 24, 16, 8 and 1 loops in Huginn, and 6, 4 and 1 loops in looped Qwen.

Fixed schedules select layers independently of data. We number layers within the part eligible for pruning and remove the same layers from every loop unless stated otherwise. In \emph{keep odd layers} (v1\_odd), we remove every even layer. In \emph{keep even layers} (v1\_even), we remove every odd layer. Both schedules remove half of the computation. In \emph{middle block, middle loops} (v2), we remove the middle half of the layers from only the middle half of the loops, reducing computation by a quarter. In \emph{prune middle quarter} (v3), we remove the middle quarter of the layers, also reducing computation by a quarter. Because the cores of Huginn and looped Qwen contain only four layers, we instead remove layer 2 (v3a) or layer 3 (v3b) in these models. In \emph{keep first half} (v4\_pruned), we remove the second half of the layers; in \emph{keep last quarter} (v5\_pruned), we remove the first three quarters. These schedules remove half and three quarters of the computation, respectively. For Section~\ref{sec:where}, we also apply v3 to a single loop $k$ of Ouro (v3\_loop$k$) and to Ouro with one loop (v3\_loops1). In Huginn, we apply v3a to one group of eight loops, from loop $8q-7$ to loop $8q$ (v3a\_q$q$). Appendix~\ref{app:schedules} specifies the layers removed in each model and illustrates every schedule.

Criterion-based schedules score each pair on calibration data and remove the lowest-ranked pairs until 10, 25 or 50\% of the layer runs have been removed. We use three criteria from the layer-pruning literature: BI~\citep{men2024shortgpt}, PPL and Taylor+~\citep{kim2024shortened}, each computed separately for every pair. PPL measures calibration perplexity after removing only the candidate pair. Taylor+ estimates the change in loss from removing a pair as $|\sum \partial \mathcal{L}/\partial y \cdot y|$, where $y$ is the pair's output. Following Shortened LLaMA, Taylor+ excludes the first four and last two layers of the model from pruning. In Ouro, this rule protects these layers in every loop. In Huginn, the prelude and coda are already excluded from pruning, so the rule protects only the first two core layers of the first loop. All criteria use 128 sequences of 2,048 tokens from the WikiText-2 training set.

\paragraph{Matching standard models.} Looped and standard Qwen require different amounts of computation, so we compare them using the proportion of all layer runs removed. Looped Qwen performs 64 layer runs in total, of which 32 are within the loop. Pruning budgets of 10, 25 and 50\% within the loop remove 3, 8 and 16 layer runs, corresponding to approximately 5, 12.5 and 25\% of all 64 runs. For standard Qwen, the corresponding budgets remove 2, 5 and 9 of its 36 layers. In all comparisons between these models, we report the reduction in computation as a proportion of all layer runs.

\input{tables/models}

\subsection{Evaluation}

We evaluate seven multiple-choice benchmarks using likelihood scoring with the LM Evaluation Harness~\citep{gao2024lmeval}: ARC-Challenge and ARC-Easy~\citep{clark2018arc}, SciQ~\citep{welbl2017sciq}, MMLU~\citep{hendrycks2021mmlu}, HellaSwag~\citep{zellers2019hellaswag}, WinoGrande~\citep{sakaguchi2020winogrande} and PIQA~\citep{bisk2020piqa}. We use the harness metric \texttt{acc\_norm} for ARC, SciQ, HellaSwag and PIQA, and \texttt{acc} for MMLU and WinoGrande. We report scores on a scale from 0 to 100 and compute their mean across the seven benchmarks. We follow the shot counts of \citet{liu2026loopcd}. For Ouro, we use 25 shots for ARC-C, 8 for ARC-E, 5 for MMLU, 10 for HellaSwag and 5 for WinoGrande. For Qwen, we use 25 shots for ARC-C and 5 for MMLU. All remaining evaluations are zero-shot, including all seven benchmarks for Huginn. We also report perplexity on the WikiText-2~\citep{merity2017wikitext} and PTB~\citep{marcus1993ptb} test sets using non-overlapping 128-token windows, following LLM-Pruner~\citep{ma2023llmpruner}. We test score differences on each benchmark using paired McNemar tests~\citep{mcnemar1947} with Holm correction~\citep{holm1979}.

\paragraph{LoopCD.} LoopCD~\citep{liu2026loopcd} contrasts the logits $z_R$ from the last loop with the logits $z_1$ from the first loop, both obtained through the same output layers. The guided logits are $z' = z_R + \omega\,(z_R - z_1)$. The fixed variant uses the same $\omega$ for every token, while the adaptive variant sets $\omega = \omega_{\max}\,[1 - (p_{(1)} - p_{(2)})]$, where $p_{(1)}$ and $p_{(2)}$ are the two largest probabilities in the unguided prediction. We use the logit form and multiple-choice settings of \citet{liu2026loopcd}: $\omega = 0.5$ and $\omega_{\max} = 1.0$ (0.5 for Huginn). After pruning, we obtain $z_1$ from the first loop and $z_R$ from the last loop of the pruned schedule.

%% file: tables/models.tex
\begin{table}[t]
\centering
\small
\caption{We prune only the part of each model given in the third column. ``Runs'' is the number of layer runs in that part, which is the unit over which we measure removed computation. The last two columns give the mean score over seven benchmarks and the WikiText-2 perplexity of each full model, without LoopCD. A dash means that the model has no loop.}
\label{tab:models}
\begin{tabular}{@{}lllrrr@{}}
\toprule
Model & Trained to loop & Pruned part & Runs & Mean score & Wiki PPL \\
\midrule
Ouro-1.4B & yes (exit gate) & all 24 layers $\times$ 4 loops & 96 & 75.66 & 20.74 \\
Ouro-2.6B & yes (exit gate) & all 48 layers $\times$ 4 loops & 192 & 80.07 & 19.54 \\
Huginn-0125 & yes (no exit loss) & 4-layer core $\times$ 32 loops & 128 & 60.82 & 22.83 \\
Looped Qwen3-4B & no (added) & layers 16--19 $\times$ 8 loops & 32 & 76.43 & 16.95 \\
Looped Qwen3-8B & no (added) & layers 16--19 $\times$ 8 loops & 32 & 78.87 & 14.67 \\
Qwen3-4B & -- & all 36 layers & 36 & 75.68 & 16.91 \\
Qwen3-8B & -- & all 36 layers & 36 & 78.74 & 14.67 \\
\bottomrule
\end{tabular}
\end{table}

%% file: sections/results.tex
\section{Results}
\label{sec:results}

\subsection{Loop removal incurs substantially smaller performance losses than layer pruning}
\label{sec:loops-vs-layers}

Table~\ref{tab:main} and Figure~\ref{fig:curves} compare loop removal and layer pruning in models trained to loop. Loop removal incurs small performance losses. Retaining three of the four loops reduces the mean score by 0.5 points in Ouro-1.4B and 1.4 points in Ouro-2.6B. Huginn loses only 0.10 points when a quarter of its loops are removed and 0.24 points when half are removed. Perplexity also changes little, increasing by only 0.16 in Huginn when half of the loops are removed.

Layer pruning incurs substantially larger losses at the same computational savings. Removing 25\% of the layer runs reduces the mean score by 18.0 to 25.6 points under the three criteria in Ouro and by 23.0 to 42.4 points under the fixed schedules. In Huginn, BI and Taylor+ incur losses of 16.95 and 14.26 points, respectively. The difference remains substantial at smaller pruning budgets. In Ouro, removing only 10\% of the layer runs reduces the mean score by 3.5 to 8.8 points, exceeding the loss from removing an entire loop, which saves 25\% of the computation. The best criterion also varies with the budget. In Ouro, PPL performs best at 10\%, while BI performs best at 25\% and 50\%.

Only two layer-pruning schedules approach the performance of loop removal, both in Huginn. PPL incurs negligible loss at budgets up to 50\% ($-0.21$), while the fixed schedule v2, which removes two core layers in loops 9--24, incurs a loss of 3.90 points. Both leave the final loops intact. Sections~\ref{sec:where} and~\ref{sec:selections} examine the importance of this choice.

The significance tests support these comparisons (Appendix~\ref{app:pvalues}). In Ouro and Huginn, every layer-pruning criterion at 25\% produces a significant decline on all seven benchmarks (Holm-corrected McNemar $p < 0.05$), except PPL in Huginn, which produces no significant declines. Loop removal also produces some significant losses. Removing a quarter of the loops reduces performance significantly on MMLU and HellaSwag in Ouro and on MMLU in Huginn. These losses are 1 point or less, with their statistical significance largely attributable to the benchmarks containing more than ten thousand questions each. A larger loss occurs on SciQ in Ouro-2.6B: retaining three loops reduces its score by 7.1 points (Holm-corrected $p \approx 3 \times 10^{-17}$), although the mean score decreases by only 1.4 points. Ouro-2.6B therefore appears to require all four loops for SciQ.

\input{tables/main}

\begin{widefigure}
\centering
\includegraphics[width=\linewidth]{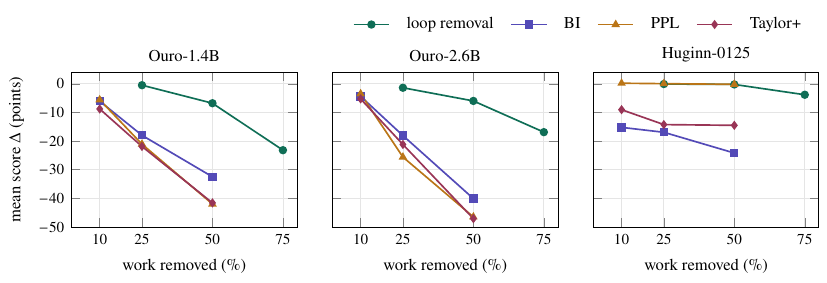}
\caption{Change in mean score (points) relative to the full model as a function of the proportion of layer runs removed from the loop. The x-axis label ``work removed'' refers to this proportion, which the text calls removed computation. Loop removal (green) incurs little loss when removing up to half of the computation in Huginn and up to a quarter in Ouro. Layer pruning produces substantially larger losses, except for PPL in Huginn, which removes layers only from early loops (Section~\ref{sec:selections}).}
\label{fig:curves}
\end{widefigure}

\subsection{The performance loss from layer pruning depends on whether the loop settles}
\label{sec:where}

A loop settles when each successive pass changes the state less than the preceding pass~\citep{kolawole2026tilted}. To examine how the performance cost of layer pruning depends on its position, we remove the same layers from selected loops. In Ouro, we apply v3, which removes the middle quarter of the layers, to a single loop. In Huginn, we remove core layer 2 from one quarter of the 32 loops. We call these schedules v3a\_q1 to v3a\_q4, where v3a\_q1 covers loops 1--8 and v3a\_q4 covers loops 25--32. Each schedule removes 6.25\% of the layer runs. Figure~\ref{fig:where} shows the results. The two model families behave differently. In Ouro, pruning a single loop reduces the mean score by 2.5 to 8.1 points. Pruning all four loops incurs a larger loss than the sum of the four individual losses: 24.3 versus 18.1 points in Ouro-1.4B and 42.4 versus 20.7 points in Ouro-2.6B. This suggests that pruning errors accumulate as each loop processes the output of the preceding loop. In Huginn, removing layer 2 from loops 1--8 or 9--16 has little effect on the mean score ($+0.10$ and $-0.39$). The same removal reduces the mean score by 3.50 points in loops 17--24 and by 18.87 points in loops 25--32. Pruning the final eight loops accounts for about 98\% of the 19.33-point loss incurred when the layer is removed from all 32 loops. Perplexity follows the same pattern, changing by $+0.00$, $+0.14$, $+2.44$ and $+130.2$ across the four groups, compared with $+138.5$ when all loops are pruned. These results suggest that Huginn's later loops correct errors introduced in early loops, whereas errors introduced in the final loops persist.

This difference is consistent with the quantization results of \citet{kolawole2026tilted}. Huginn's loop settles, allowing the final loops at full precision to recover a quantized model. Ouro's loop does not settle, so their account provides no corresponding guarantee for Ouro. We observe the same distinction under layer pruning, suggesting that whether a loop settles also determines where layers can be removed with little performance loss. This property may also explain why Huginn loses little performance when running 16 loops instead of 32: under loop removal, the last completed loop remains intact and is followed directly by the readout.

\begin{widefigure}
\centering
\includegraphics[width=\linewidth]{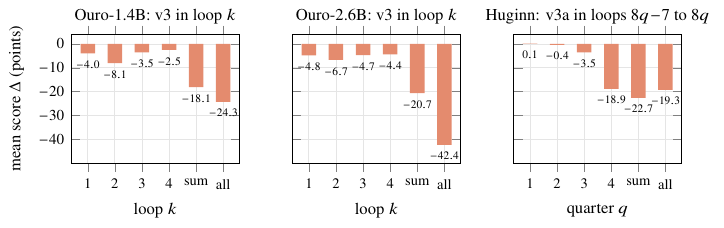}
\caption{Change in mean score (points) relative to the full model when the same layers are pruned from only some of the loops. In the two Ouro panels, bar $k$ applies v3, which prunes the middle quarter of the layers, in loop $k$ only. In
the Huginn panel, bar $q$ prunes core layer 2 in the $q$-th quarter of the 32 loops, that is, in loops $8q-7$ to $8q$ (loops 1--8 for $q=1$ and loops 25--32 for $q=4$). ``sum'' adds the losses of the four bars, while ``all'' prunes the
same layers in every loop. In Ouro, pruning all loops incurs a larger loss than the sum of the individual losses. In Huginn, nearly all the loss comes from pruning the final quarter of the loops.}
\label{fig:where}
\end{widefigure}

\subsection{In Huginn, the best layer-pruning criterion approximates loop removal}
\label{sec:selections}

\begin{figure}[t]
\centering
\resizebox{\linewidth}{!}{\includegraphics{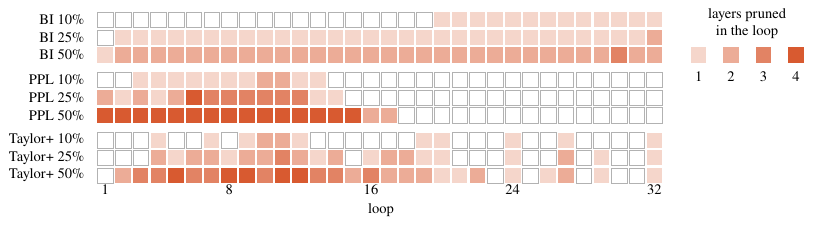}}
\caption{Each cell gives the number of core layers (0--4) that a criterion removes in one of Huginn's 32 loops, at pruning budgets of 10, 25 and 50\%. BI consistently selects pairs in late loops. PPL selects pairs only in early loops and removes entire early loops at 50\%. Taylor+ selects pairs mostly in loops 4--19, with a few in late loops.}
\label{fig:selections}
\end{figure}

Figure~\ref{fig:selections} shows the pairs selected by each criterion in Huginn. The criteria differ primarily in which loops they prune, which likely explains their differences in performance.

\textbf{BI} consistently selects pairs in late loops. At 10\%, it removes layer 3 from loops 20--32. At 25\%, it removes layer 3 from almost every loop, and at 50\%, it
removes layers 2 and 3 from almost every loop. BI scores each pair by how much it changes its input. Because the state changes little in late loops, these pairs receive low scores. At 10\%, no intact loop follows the selected pairs, which likely explains the 15.23-point loss even at this budget.

\textbf{Taylor+} selects pairs mostly in loops 4--19, with a few in loops 24, 27, 29 and 32. These late pairs likely account for its losses of 9 to 15 points.

\textbf{PPL} selects pairs only in early loops: loops 3--13 at 10\% and loops 1--14 at 25\%. At 50\%, it removes all four layers from loops 1--15 and two layers each from loops 16 and 17. This schedule approximates the removal of 16 entire loops and incurs a similar loss to running 16 loops ($-0.21$ against $-0.24$). PPL therefore identifies pairs that can be removed with negligible performance loss, all of which lie in early loops. At 50\%, the selected pairs cover entire early loops, producing a schedule close to loop removal.

\subsection{Models trained to loop are not more sensitive to layer pruning than standard models}
\label{sec:fragility}

We expected looped models to be more sensitive to layer pruning because a removed layer can be absent from every loop. The results in Table~\ref{tab:fragility} do not support this hypothesis. When approximately a quarter of the computation is removed, the best criterion incurs losses of 18.0 and 18.1 points in the two Ouro models, compared with 17.8 and 19.3 points in standard Qwen3-4B and Qwen3-8B. In Huginn, BI and Taylor+ produce losses of a similar magnitude (16.95 and 14.26 points). PPL in Huginn is the only criterion that incurs negligible loss, because it selects pairs only in early loops.

Differences among criteria within a model can exceed the differences between looped and standard models. In standard Qwen3-8B, for example, the three criteria differ by about 10 points at 25\%. Looped and standard models thus exhibit similar sensitivity to layer pruning. Looped models additionally allow computation to be reduced by removing loops, which incurs much smaller performance losses.

\input{tables/fragility}

\subsection{Layer pruning incurs small performance losses when the loop is added without training}
\label{sec:added}

We use looped Qwen3 as a control in which the loop is introduced without training. Adding the loop changes the mean score by only $+0.75$ points for 4B and $+0.13$ points for 8B relative to the standard models. Removing almost any layers within this loop incurs far smaller losses than in standard Qwen3 or in models trained to
loop (Table~\ref{tab:standard}). When 25\% of all layer runs are removed, looped Qwen3 loses 0.7 to 4.6 points, compared with 17.8 to 34.8 points in standard Qwen3.

The smaller losses in looped Qwen3 likely reflect the fact that all removed layer runs belong to the added loop and that each damped step moves the state only one eighth of the way towards the block's output. Models trained to loop behave differently. In Ouro, retaining only one loop reduces the mean score by 16.9 to 23.2 points, indicating a substantial contribution from the additional loops, even though retaining three of the four loops incurs little loss.

\input{tables/standard}

\subsection{LoopCD does not recover the loss from layer pruning}
\label{sec:loopcd}

For loop removal, we compare against the full model without LoopCD, since the objective is to match its performance at a lower computational cost. In Ouro-1.4B, three loops with fixed LoopCD match the full model's mean score ($+0.04$ points). In Ouro-2.6B, three loops with fixed LoopCD incur a loss of 0.68 points, compared with 1.36 points without LoopCD. In looped Qwen3-8B, six loops with adaptive LoopCD achieve a mean score of 79.62, exceeding the full model by 0.75 points.

For layer pruning, we compare against the full model under the same LoopCD setting to isolate the effect of pruning. LoopCD does not meaningfully reduce the performance loss in any model. In Ouro and looped Qwen3, it recovers at most about 1.2 points.. In Ouro, it increases the losses from BI and v2. At 25\%, BI incurs losses of 20.6 points with fixed LoopCD and 21.1 points with adaptive LoopCD in Ouro-1.4B, compared with 18.0 points without LoopCD. In Ouro-2.6B, v2 incurs losses of 34.4 and 37.9 points, compared with 25.4 points without LoopCD. For PPL and Taylor+, the changes remain within about 2 points (Appendix~\ref{app:more}). In Huginn, BI at 25\% incurs losses of 17.37 points with fixed LoopCD and 17.75 points with adaptive LoopCD, compared with 16.95 points without it.

LoopCD also increases perplexity at full depth. In Ouro-1.4B, perplexity rises from 20.7 to 26.6 with fixed LoopCD and to 35.7 with adaptive LoopCD. In Huginn, it rises from 22.8 to 30.5 and 27.9, respectively. At full depth in Huginn, fixed and adaptive LoopCD improve ARC-C by 2.2 and 1.7 points but reduce MMLU by 3.2 and 2.9 points, leaving the mean score nearly unchanged (Appendix~\ref{app:huginn}).

These results are consistent with how LoopCD modifies the logits. LoopCD adds a multiple of the difference between the final and first loops to the final logits, amplifying the contribution of later loops. After loop removal, the remaining loops are intact, so this difference likely continues to improve the prediction. After layer pruning, later loops also contain errors introduced by the removed pairs, which LoopCD likely amplifies. This would explain the larger losses with v2, which removes layers from middle loops, and with BI in Ouro. LoopCD is therefore a useful addition to loop removal but should not be combined with layer pruning. Its higher perplexity also warrants evaluating generation quality before applying it beyond multiple-choice tasks.

%% file: tables/main.tex
\begin{widetable}
\centering
\small
\caption{We
compare loop removal and layer pruning at the same removed computation, measured as the share of the loop's layer runs. Each
change is relative to the full model without LoopCD and is given for the mean score over seven benchmarks (points)
and for WikiText-2 perplexity. ``Loops'' is loop removal. ``Fixed'' gives the best and the worst fixed schedule with
the same work, and the single fixed schedule at 75\% (Appendix~\ref{app:schedules}). The best option in each row is
in bold, and the worst layer criterion is underlined. A dash means that the setting was not run. The per-benchmark values of the Huginn rows not shown in
Table~\ref{tab:huginn-full} come from the same runs.}
\label{tab:main}
\setlength{\tabcolsep}{3pt}
\begin{tabular}{@{}llrrrrrrrrr@{}}
\toprule
& & \multicolumn{5}{c}{Mean score $\Delta$ (points)} & \multicolumn{4}{c}{WikiText-2 perplexity $\Delta$} \\
\cmidrule(lr){3-7} \cmidrule(l){8-11}
Model & Work & Loops & BI & PPL & Taylor+ & Fixed (best / worst) & Loops & BI & PPL & Taylor+ \\
\midrule
\multirow{4}{*}{Ouro-1.4B} & 10\% & -- & $-6.1$ & $\mathbf{-5.6}$ & \underline{$-8.8$} & -- & -- & $+10.3$ & $+4.3$ & $+6.3$ \\
& 25\% & $\mathbf{-0.5}$ & $-18.0$ & $-21.1$ & \underline{$-21.9$} & $-23.0$ / $-24.3$ & $+2.4$ & $+79.9$ & $+30.2$ & $+29.2$ \\
& 50\% & $\mathbf{-6.8}$ & $-32.5$ & \underline{$-42.0$} & $-41.6$ & $-41.2$ / $-43.2$ & $+23.3$ & $+2305$ & $+1415$ & $+1806$ \\
& 75\% & $\mathbf{-23.2}$ & -- & -- & -- & $-43.9$ & $+230.7$ & -- & -- & -- \\
\midrule
\multirow{4}{*}{Ouro-2.6B} & 10\% & -- & $-4.4$ & $\mathbf{-3.5}$ & \underline{$-5.3$} & -- & -- & $+8.0$ & $+2.1$ & $+11.7$ \\
& 25\% & $\mathbf{-1.4}$ & $-18.1$ & \underline{$-25.6$} & $-21.2$ & $-25.4$ / $-42.4$ & $+1.2$ & $+62.8$ & $+32.2$ & $+55.5$ \\
& 50\% & $\mathbf{-6.0}$ & $-40.1$ & $-46.5$ & \underline{$-47.1$} & $-41.3$ / $-48.0$ & $+11.7$ & $+1703$ & $+1438$ & $+3960$ \\
& 75\% & $\mathbf{-16.9}$ & -- & -- & -- & $-47.5$ & $+92.0$ & -- & -- & -- \\
\midrule
\multirow{4}{*}{Huginn-0125} & 10\% & -- & \underline{$-15.23$} & $\mathbf{+0.18}$ & $-9.06$ & -- & -- & $+85.8$ & $+0.01$ & $+29.3$ \\
& 25\% & $-0.10$ & \underline{$-16.95$} & $\mathbf{+0.03}$ & $-14.26$ & $-3.90$ / $-19.33$ & $0.00$ & $+177.3$ & $+0.06$ & $+48.7$ \\
& 50\% & $-0.24$ & \underline{$-24.19$} & $\mathbf{-0.21}$ & $-14.52$ & $-23.40$ / $-27.47$ & $+0.16$ & $+674.0$ & $+0.21$ & $+54.4$ \\
& 75\% & $\mathbf{-3.84}$ & -- & -- & -- & $-28.16$ & $+3.27$ & -- & -- & -- \\
\bottomrule
\end{tabular}
\end{widetable}

%% file: tables/fragility.tex
\begin{table}[t]
\centering
\small
\caption{We give the
change in mean score (points) relative to the full model for the best layer criterion in each model, with about a quarter of the computation removed. For Huginn, we also give the best criterion other than PPL, since PPL prunes only in the early
loops. In Ouro and Huginn, the work is 25\% of the loop's layer runs. In standard Qwen3, it is 9 of 36 layers.}
\label{tab:fragility}
\begin{tabular}{@{}llr@{}}
\toprule
Model & Criterion & Mean score $\Delta$ \\
\midrule
Ouro-1.4B & BI & $-18.0$ \\
Ouro-2.6B & BI & $-18.1$ \\
Huginn-0125 & Taylor+, best except PPL (BI: $-16.95$) & $-14.26$ \\
Huginn-0125 & PPL (prunes only early loops) & $+0.03$ \\
Qwen3-4B (standard) & PPL & $-17.8$ \\
Qwen3-8B (standard) & PPL & $-19.3$ \\
\bottomrule
\end{tabular}
\end{table}

%% file: tables/standard.tex
\begin{table}[t]
\centering
\small
\caption{We compare looped and standard Qwen3 at the same share of all layer runs removed, without LoopCD. Each change
in mean score (points) is relative to the unpruned version of the same model. In looped Qwen3, we prune only the
added loop, and in standard Qwen3, we remove whole layers. The best option in each row is in bold, separately for
looped and standard Qwen3. A dash means that the setting was not run.}
\label{tab:standard}
\setlength{\tabcolsep}{4pt}
\begin{tabular}{@{}llrrrrrrr@{}}
\toprule
& & \multicolumn{4}{c}{Looped Qwen3} & \multicolumn{3}{c}{Standard Qwen3} \\
\cmidrule(lr){3-6} \cmidrule(l){7-9}
Size & Work & Loops & BI & PPL & Taylor+ & BI & PPL & Taylor+ \\
\midrule
\multirow{3}{*}{4B} & ${\approx}5\%$ & -- & $-0.1$ & $-0.1$ & $\mathbf{0.0}$ & $-3.0$ & $\mathbf{-2.5}$ & $-4.1$ \\
 & ${\approx}12.5\%$ & $\mathbf{-0.5}$ & $\mathbf{-0.5}$ & $-2.2$ & $-1.1$ & $\mathbf{-8.2}$ & $-11.5$ & $-12.2$ \\
 & $25\%$ & $\mathbf{-1.8}$ & $\mathbf{-1.8}$ & $-4.6$ & $-2.7$ & $-25.9$ & $\mathbf{-17.8}$ & $-34.8$ \\
\midrule
\multirow{3}{*}{8B} & ${\approx}5\%$ & -- & $+0.1$ & $+0.2$ & $\mathbf{+0.3}$ & $-2.4$ & $\mathbf{-1.4}$ & $-2.4$ \\
 & ${\approx}12.5\%$ & $\mathbf{0.0}$ & $-0.1$ & $-0.7$ & $-0.1$ & $\mathbf{-8.7}$ & $-11.2$ & $-11.8$ \\
 & $25\%$ & $-0.8$ & $\mathbf{-0.7}$ & $-1.7$ & $-1.5$ & $-28.3$ & $\mathbf{-19.3}$ & $-29.3$ \\
\bottomrule
\end{tabular}
\end{table}

%% file: sections/discussion.tex
\section{Discussion}
\label{sec:discussion}

\paragraph{Why layer pruning incurs larger losses than in earlier work.} ShortGPT and Shortened LLaMA report small performance losses after removing a quarter of the layers~\citep{men2024shortgpt,kim2024shortened}. At the same pruning proportion, our standard Qwen3 models lose 17.8 to 34.8 points. Four differences likely account for much of this gap. First, many of the earlier results include recovery training, whereas we perform none. Second, Shortened LLaMA primarily evaluates commonsense tasks such as PIQA and WinoGrande, where chance performance is already 50\%, making absolute score reductions appear smaller. Our evaluation also includes knowledge tasks such as MMLU (5-shot), ARC-C (25-shot) and SciQ. In standard Qwen3-8B at 25\%, PIQA declines by 6.6 to 17.9 points, while MMLU declines by 15.9 to 47.0 points (Table~\ref{tab:full-qwen8b-dense}). \citet{jaiswal2024compressing} report a similar difference between commonsense and knowledge tasks. Third, perplexity does not reflect much of the performance loss, as discussed below. Fourth, Qwen3 is pretrained on 36 trillion tokens~\citep{yang2025qwen3}, compared with 1 to 2 trillion tokens for LLaMA, Vicuna and Llama 2, the main models evaluated in earlier work~\citep{touvron2023llama,chiang2023vicuna,touvron2023llama2}. Models trained on more tokens may have fewer redundant layers. The ShortGPT results provide indirect support for this explanation: removing a quarter of the layers reduces MMLU by only 2.8 points in Llama 2 13B~\citep{men2024shortgpt}, compared with at least 15.9 points in standard Qwen3-8B. We do not test this explanation directly.

\paragraph{No layer-pruning criterion performs best on both metrics.} The PPL criterion selects pairs whose removal produces the smallest increase in calibration perplexity, using WikiText-2 as the calibration dataset. As expected, it yields the lowest WikiText-2 perplexity in most settings. However, this does not ensure that performance on knowledge tasks is preserved. In standard Qwen3-8B with 5 of 36 layers removed, PPL reduces MMLU by 28.5 points, compared with 1.9 points for BI and 3.7 points for Taylor+. We therefore report benchmark scores and perplexity separately and do not identify a single best criterion.

\paragraph{Perplexity is an unreliable guide to layer pruning.} \citet{jaiswal2024compressing} show that perplexity can remain nearly unchanged after compression while performance on knowledge-intensive tasks declines sharply. We observe a similar discrepancy both when perplexity is used to evaluate pruned models and when it is used to select layers for removal. With PPL at 25\%, WikiText-2 perplexity in standard Qwen3-8B increases from 14.67 to 29.01, substantially less than with BI ($+3{,}061$) or Taylor+ ($+442.9$). Nevertheless, its MMLU score falls from 76.78 to 29.81, close to chance (25). The layers most important for perplexity therefore differ from those most important for knowledge tasks. Pruned models, whether looped or standard, should be evaluated on knowledge tasks such as MMLU. Low perplexity alone does not establish that pruning has preserved model performance.

\paragraph{Practical recommendations.} Our results suggest the following sequence for pruning a looped model. First, reduce the number of loops. In our models, removing a quarter of the loops reduces the mean score by at most 1.4 points, and Huginn retains nearly the same score with half of its loops. This requires neither calibration data nor a search over pruning schedules. Second, if further computational savings are needed, assess whether the loop settles before selecting layers for pruning. One direct check is whether $\lVert s_{k+1}-s_k\rVert$ decreases over the final loops, where $s_k$ is the state after loop $k$. Another is to remove one layer from each quarter of the loops separately, as in Section~\ref{sec:where}. If performance declines only when the final quarter is pruned, as in Huginn, the loop likely settles. Third, for a model whose loop settles, restrict layer pruning to early loops. In Huginn, the fixed schedule v2 leaves the final loops intact and incurs a loss of 3.90 points, while PPL removes half of the computation with negligible loss by selecting entire early loops. BI instead selects late pairs in Huginn, so we advise against using it in models whose loops settle. Fourth, for a model whose loop does not settle, as in Ouro, every loop contributes to performance and pruning errors accumulate across loops. Layer pruning should therefore remain limited: removing even 10\% of the layer runs reduces the mean score by 3.5 to 8.8 points. Finally, evaluate every pruned model on knowledge tasks as well as perplexity.

\paragraph{Limitations.} We study two model families trained to loop, developed by two groups. Ouro and Huginn also differ in training, so we cannot determine whether settling causes their different responses to pruning or is merely associated with them. Our controls differ from the looped models in training data and procedures, so the sensitivity comparison concerns observed performance losses rather than matched models. We perform no recovery training, and our criteria rank each pair once rather than re-ranking after each removal as in SLEB~\citep{song2024sleb}. Recovery training and iterative re-ranking would primarily reduce the much larger losses from layer pruning and may therefore narrow the gap with loop removal, but we do not measure this effect. Huginn's zero-shot MMLU score (30.9) is close to chance (25), which limits the observable decline towards chance performance. We use one sample of Huginn's initial noise per question; another sample could change the predictions on a few borderline questions. Taylor+ gradients in Huginn pass through all 32 loops, whereas Huginn was trained with backpropagation through only some loops~\citep{geiping2025huginn}, which may make its Taylor+ scores less reliable. Finally, we measure only benchmark scores and perplexity. These benchmarks score multiple-choice answers by likelihood, and loop removal may cost more in long generation, where errors can compound. Reducing the number of loops can weaken refusal behaviour~\citep{azizi2026fewer}, and we do not evaluate safety. Future work should test whether settling causes the differences between model families under controlled conditions and quantify how much recovery training reduces the performance cost of layer pruning.

%% file: sections/conclusion.tex
\section{Conclusion}
\label{sec:conclusion}

We compared loop removal and layer pruning as methods for reducing the inference cost of looped language models without recovery training. At matched computational savings, loop removal incurs small performance losses, whereas layer pruning produces substantially larger losses in almost all cases. The performance cost of layer pruning depends on which loops are pruned, with distinct patterns associated with whether the loop settles. In Ouro, whose loop does not settle, pruning errors accumulate across loops. In Huginn, whose loop settles, later loops appear to correct errors introduced in early loops, while pruning the final loops causes lasting performance loss. The best layer-pruning criterion in Huginn selects pairs only in early loops. When half of the computation is removed, these pairs cover entire early loops, closely approximating loop removal. Models trained to loop exhibit similar sensitivity to layer pruning as standard models, but they also allow computation to be reduced by removing loops. LoopCD partially recovers the loss from loop removal in Ouro but does not recover the loss from layer pruning. We therefore recommend reducing the number of loops first. If further savings are needed, layer pruning should be restricted to loops whose errors subsequent loops can correct. Every pruned model should be evaluated on knowledge tasks as well as perplexity.

%% file: sections/appendix.tex
\section{Schedules}
\label{app:schedules}

\begin{figure}[H]
\centering
\resizebox{\linewidth}{!}{\includegraphics{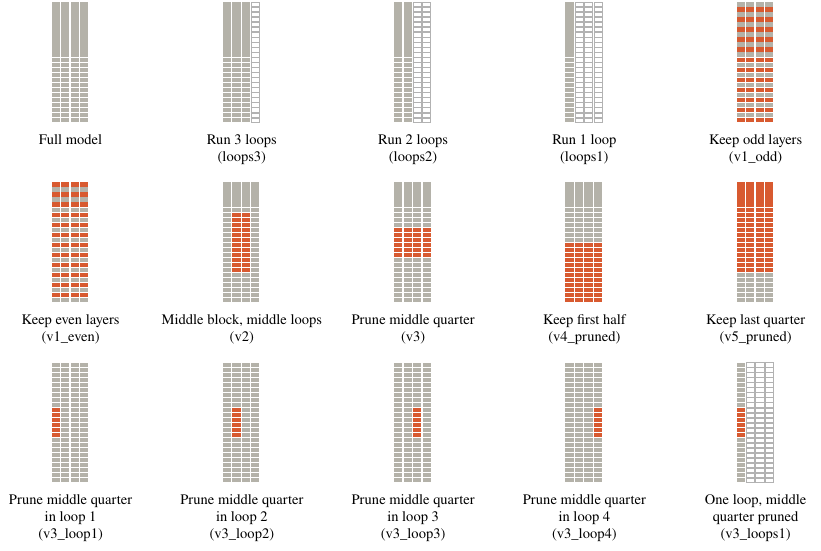}}
\caption{Fixed schedules for Ouro-1.4B (24 layers, 4 loops).}
\label{fig:grids-ouro14}
\end{figure}

\begin{figure}[H]
\centering
\resizebox{\linewidth}{!}{\includegraphics{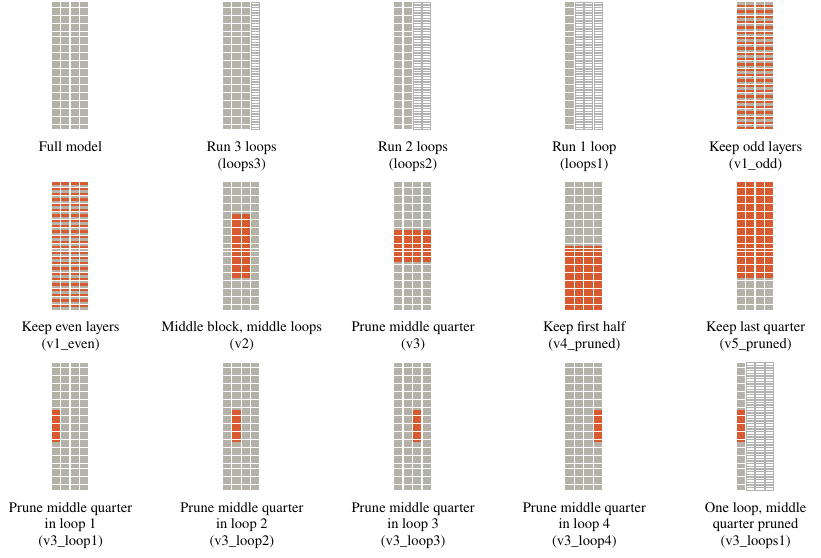}}
\caption{Fixed schedules for Ouro-2.6B (48 layers, 4 loops).}
\label{fig:grids-ouro26}
\end{figure}

\begin{figure}[H]
\centering
\resizebox{0.9\linewidth}{!}{\includegraphics{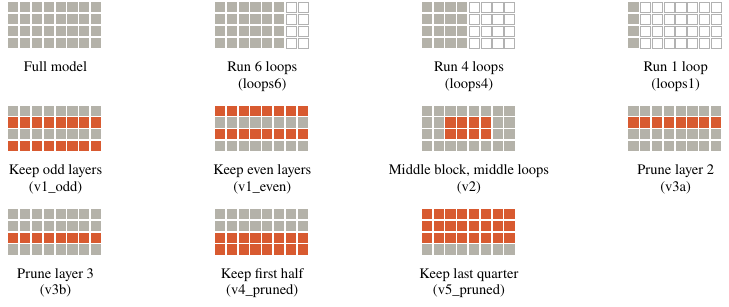}}
\caption{Fixed schedules for looped Qwen3-4B and Qwen3-8B (block layers 1--4, which are model layers 16--19, and 8
loops). Layers 1--15 and 20--36 always run once.}
\label{fig:grids-qwen}
\end{figure}

\begin{figure}[H]
\centering
\resizebox{0.85\linewidth}{!}{\includegraphics{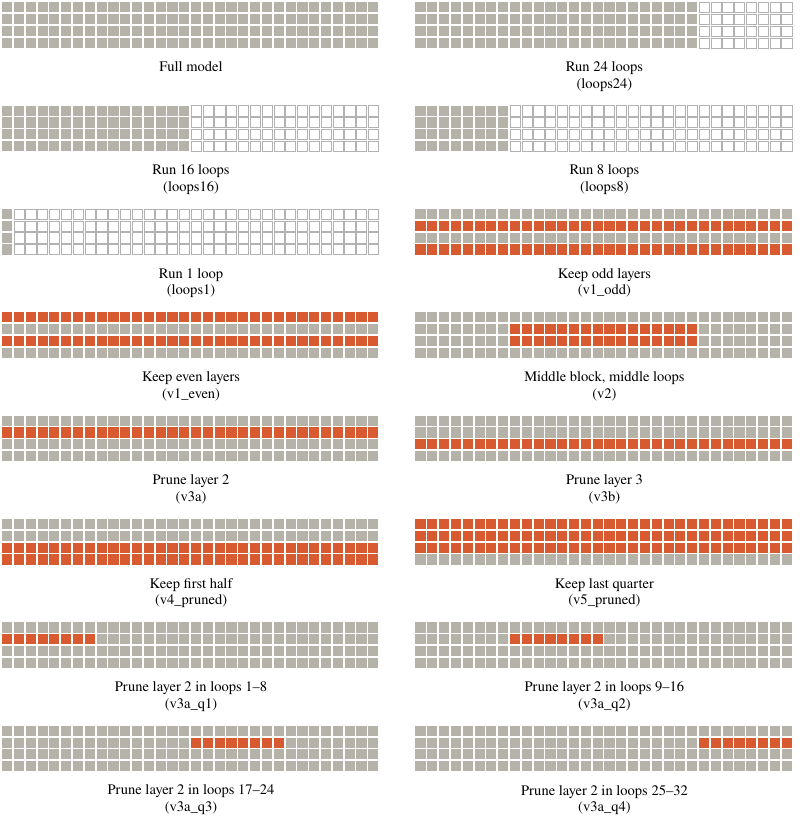}}
\caption{Fixed schedules for Huginn-0125 (4 core layers, 32 loops). The prelude and the coda always run.}
\label{fig:grids-huginn}
\end{figure}

Table~\ref{tab:schedules} lists the fixed schedules, and Figures~\ref{fig:grids-ouro14}--\ref{fig:grids-huginn} show
them as grids. In each grid, the columns are loops and the rows are layers. Loop 1 is on the left, and layer 1 is at
the top. A gray cell is a layer that runs, and an orange cell is a layer that we skip in that loop. An empty column is
a loop that does not run.

For the criterion-based schedules, we round each budget to the nearest whole number of pairs. In Huginn, the budgets
of 10, 25 and 50\% are 13, 32 and 64 of the 128 pairs.

\input{tables/schedules}

\section{Significance}
\label{app:pvalues}

We compare each pruned model with the full model, and each LoopCD result with the same schedule without LoopCD. Both
comparisons use paired McNemar tests on per-question correctness. We apply Holm correction separately for each model, each benchmark and each kind of comparison. Table~\ref{tab:pvalues} marks which changes with about a quarter of the computation removed are significant

\input{tables/pvalues}

\section{Implementation checks}
\label{app:repro}

\input{tables/repro}

Our Huginn implementation runs the original modules in a loop that can skip any (layer, loop) pair. With no pruning
and the same initial state, it matches the original forward pass bitwise.

Table~\ref{tab:repro} compares our ARC-C scores with the LoopCD paper. For Huginn, five of six values are within
three questions. Our initial noise differs from the paper's, so the answers to a few borderline questions are expected
to change. The paper gives the same unguided score for 32 and 16 loops, while ours differ by 0.17 points. For Ouro,
all six values are within 0.35 points of the paper, which is four questions. Our full-model scores on the other
benchmarks are also close to the LoopCD paper. For Ouro-1.4B, ARC-E and SciQ are identical, and HellaSwag, WinoGrande
and PIQA are within 0.6 points. The exception is MMLU, where we obtain 67.43 for Ouro-1.4B against 44.45, and 30.90
for Huginn against 33.47. This suggests that the two setups use different MMLU prompts or task variants. All our
comparisons are made within one setup, so this difference does not affect them. Our looped Qwen3-4B scores higher than
the looped Qwen3 of the LoopCD paper, probably because the checkpoints differ, so we do not count it as a
reproduction.

\section{Huginn per benchmark}
\label{app:huginn}

\input{tables/huginn_full}

Table~\ref{tab:huginn-full} gives per-benchmark results for the main Huginn schedules. With LoopCD, BI at 25\% loses 17.37 points (fixed) and 17.75 points (adaptive) relative to the full model with the same setting, against 16.95 points without LoopCD. The pattern of
Section~\ref{sec:where}, where almost all the damage comes from the last quarter of the loops, holds on every
benchmark. Huginn's MMLU score is close to chance, so no schedule loses more than about 8 points on it.

\section{Further results}
\label{app:more}

Tables~\ref{tab:full-ouro14}, \ref{tab:full-ouro26}, \ref{tab:full-qwen4b-loop}, \ref{tab:full-qwen8b-loop}, \ref{tab:full-qwen4b-dense} and~\ref{tab:full-qwen8b-dense} give per-benchmark results without LoopCD for every
other model, and Tables~\ref{tab:loopcd-ouro} and~\ref{tab:loopcd-qwen} give the mean score with each LoopCD setting.

\input{tables/appendix_full}

%% file: tables/schedules.tex
\begin{table}[H]
\centering
\small
\caption{Fixed schedules. A pruned layer is skipped in that loop, and the loop still runs. Layers are numbered inside
the pruned part: all layers in Ouro, the core in Huginn, and block layers 1--4 (model layers 16--19) in looped Qwen.
A dash means that the schedule is not used for that model.}
\label{tab:schedules}
\setlength{\tabcolsep}{3pt}
\resizebox{\linewidth}{!}{%
\begin{tabular}{@{}lllll@{}}
\toprule
Schedule (code) & Ouro-1.4B (24 $\times$ 4) & Ouro-2.6B (48 $\times$ 4) & Looped Qwen (4 $\times$ 8) & Huginn (4 $\times$ 32) \\
\midrule
Run $N$ loops (loops$N$) & first 3, 2, 1 loops & same & first 6, 4, 1 loops & first 24, 16, 8, 1 loops \\
Keep odd layers (v1\_odd) & prune even layers & same & prune 2, 4 & prune 2, 4 \\
Keep even layers (v1\_even) & prune odd layers & same & prune 1, 3 & prune 1, 3 \\
Middle block, middle loops (v2) & prune 7--18 in loops 2--3 & prune 13--36 in loops 2--3 & prune 2--3 in loops 3--6
  & prune 2--3 in loops 9--24 \\
Prune middle quarter (v3) & prune 10--15 & prune 19--30 & -- & -- \\
Prune layer 2 / 3 (v3a / v3b) & -- & -- & prune 2 / prune 3 & prune 2 / prune 3 \\
Keep first half (v4\_pruned) & prune 13--24 & prune 25--48 & prune 3--4 & prune 3--4 \\
Keep last quarter (v5\_pruned) & prune 1--18 & prune 1--36 & prune 1--3 & prune 1--3 \\
Prune middle quarter in loop $k$ (v3\_loop$k$) & v3 in loop $k$ only & same & -- & -- \\
One loop, middle quarter pruned (v3\_loops1) & one loop, with v3 & same & -- & -- \\
Prune layer 2 in loops $8q{-}7$ to $8q$ (v3a\_q$q$) & -- & -- & -- & v3a in loops $8q{-}7$ to $8q$ \\
\bottomrule
\end{tabular}}
\end{table}

%% file: tables/pvalues.tex
\begin{table}[H]
\centering
\scriptsize
\caption{Each entry is the change in score (points) relative to the full model with about a quarter of the computation removed. In
Ouro and Huginn, this is 25\% of the loop's layer runs. In Qwen3, it is 25\% of all layer runs, which is 16 of 64 in
looped Qwen3 and 9 of 36 in standard Qwen3. An asterisk marks a Holm-corrected McNemar $p < 0.05$.}
\label{tab:pvalues}
\setlength{\tabcolsep}{3pt}
\begin{tabular}{@{}llrrrrrrr@{}}
\toprule
Model & Schedule & ARC-C & ARC-E & SciQ & MMLU & HellaS. & WinoG. & PIQA \\
\midrule
\multirow{4}{*}{Ouro-1.4B} & Run 3 loops (loops3) & $-0.8$ & $+0.0$ & $-0.3$ & $-0.8^{*}$ & $-0.5^{*}$ & $-0.5$ & $-0.7$ \\
 & BI & $-20.1^{*}$ & $-23.6^{*}$ & $-16.0^{*}$ & $-21.9^{*}$ & $-22.1^{*}$ & $-8.4^{*}$ & $-13.6^{*}$ \\
 & PPL & $-26.0^{*}$ & $-17.0^{*}$ & $-10.4^{*}$ & $-41.3^{*}$ & $-28.8^{*}$ & $-17.2^{*}$ & $-6.7^{*}$ \\
 & Taylor+ & $-29.0^{*}$ & $-19.5^{*}$ & $-5.6^{*}$ & $-40.0^{*}$ & $-33.1^{*}$ & $-17.2^{*}$ & $-8.6^{*}$ \\
\midrule
\multirow{4}{*}{Ouro-2.6B} & Run 3 loops (loops3) & $-1.2$ & $+0.1$ & $-7.1^{*}$ & $-1.0^{*}$ & $-0.4^{*}$ & $-0.5$ & $+0.5$ \\
 & BI & $-22.7^{*}$ & $-21.9^{*}$ & $-12.2^{*}$ & $-29.6^{*}$ & $-20.9^{*}$ & $-8.0^{*}$ & $-11.3^{*}$ \\
 & PPL & $-30.0^{*}$ & $-24.2^{*}$ & $-18.3^{*}$ & $-41.1^{*}$ & $-31.2^{*}$ & $-21.6^{*}$ & $-12.5^{*}$ \\
 & Taylor+ & $-26.3^{*}$ & $-20.2^{*}$ & $-6.1^{*}$ & $-42.3^{*}$ & $-23.3^{*}$ & $-18.1^{*}$ & $-11.9^{*}$ \\
\midrule
\multirow{4}{*}{Huginn-0125} & Run 24 loops (loops24) & $+0.0$ & $-0.3$ & $+0.0$ & $-0.8^{*}$ & $-0.1$ & $+0.4$ & $+0.1$ \\
 & BI & $-12.9^{*}$ & $-25.5^{*}$ & $-19.2^{*}$ & $-6.5^{*}$ & $-31.7^{*}$ & $-8.7^{*}$ & $-14.3^{*}$ \\
 & PPL & $+0.7$ & $-0.0$ & $-0.2$ & $-0.4$ & $-0.1$ & $+0.0$ & $+0.2$ \\
 & Taylor+ & $-7.8^{*}$ & $-21.6^{*}$ & $-25.7^{*}$ & $-7.4^{*}$ & $-21.2^{*}$ & $-6.2^{*}$ & $-10.0^{*}$ \\
\midrule
\multirow{4}{*}{Looped Qwen3-4B} & Run 4 loops (loops4) & $-3.6^{*}$ & $-2.7^{*}$ & $-0.2$ & $-2.7^{*}$ & $-1.9^{*}$ & $-1.6$ & $-0.3$ \\
 & BI & $-3.2^{*}$ & $-3.2^{*}$ & $-0.3$ & $-2.7^{*}$ & $-1.5^{*}$ & $-1.7$ & $-0.1$ \\
 & PPL & $-6.3^{*}$ & $-6.7^{*}$ & $-1.5^{*}$ & $-8.9^{*}$ & $-3.3^{*}$ & $-5.2^{*}$ & $-0.2$ \\
 & Taylor+ & $-5.2^{*}$ & $-2.7^{*}$ & $-0.5$ & $-5.5^{*}$ & $-2.0^{*}$ & $-3.0$ & $+0.2$ \\
\midrule
\multirow{4}{*}{Looped Qwen3-8B} & Run 4 loops (loops4) & $-0.1$ & $-1.0$ & $+0.0$ & $-2.1^{*}$ & $-1.6^{*}$ & $+0.2$ & $-0.7$ \\
 & BI & $+0.3$ & $-1.1$ & $+0.0$ & $-2.2^{*}$ & $-1.5^{*}$ & $-0.2$ & $-0.1$ \\
 & PPL & $-2.3$ & $+0.5$ & $-0.4$ & $-6.2^{*}$ & $-2.5^{*}$ & $-0.7$ & $-0.4$ \\
 & Taylor+ & $-1.4$ & $-0.2$ & $-0.3$ & $-5.1^{*}$ & $-1.8^{*}$ & $-1.3$ & $-0.1$ \\
\midrule
\multirow{3}{*}{Qwen3-4B} & BI & $-26.9^{*}$ & $-32.6^{*}$ & $-28.6^{*}$ & $-43.9^{*}$ & $-22.5^{*}$ & $-12.5^{*}$ & $-14.5^{*}$ \\
 & PPL & $-20.5^{*}$ & $-11.3^{*}$ & $-7.9^{*}$ & $-42.3^{*}$ & $-19.3^{*}$ & $-17.0^{*}$ & $-6.4^{*}$ \\
 & Taylor+ & $-35.2^{*}$ & $-42.8^{*}$ & $-48.7^{*}$ & $-45.5^{*}$ & $-34.1^{*}$ & $-15.9^{*}$ & $-21.6^{*}$ \\
\midrule
\multirow{3}{*}{Qwen3-8B} & BI & $-28.3^{*}$ & $-39.4^{*}$ & $-31.4^{*}$ & $-44.0^{*}$ & $-24.1^{*}$ & $-17.2^{*}$ & $-13.8^{*}$ \\
 & PPL & $-22.4^{*}$ & $-11.4^{*}$ & $-9.5^{*}$ & $-47.0^{*}$ & $-20.2^{*}$ & $-17.8^{*}$ & $-6.6^{*}$ \\
 & Taylor+ & $-35.3^{*}$ & $-41.0^{*}$ & $-39.3^{*}$ & $-15.9^{*}$ & $-36.6^{*}$ & $-19.1^{*}$ & $-17.9^{*}$ \\
\bottomrule
\end{tabular}
\end{table}

\begin{table}[H]
\centering
\scriptsize
\caption{Each entry is the change in score (points) relative to the same schedule without LoopCD. An asterisk marks a Holm-corrected McNemar $p < 0.05$.}
\label{tab:pvalues-loopcd}
\setlength{\tabcolsep}{3pt}
\begin{tabular}{@{}llrrrrrrr@{}}
\toprule
Model & Schedule & ARC-C & ARC-E & SciQ & MMLU & HellaS. & WinoG. & PIQA \\
\midrule
\multirow{4}{*}{Ouro-1.4B} & all loops, fixed & $+2.0$ & $+0.3$ & $+0.5$ & $-0.3$ & $+0.9^{*}$ & $-0.6$ & $+0.4$ \\
 & all loops, adaptive & $+1.1$ & $+0.0$ & $+0.5$ & $-0.6$ & $+1.3^{*}$ & $-2.4$ & $+0.1$ \\
 & 3 loops, fixed & $+1.5$ & $+0.5$ & $+0.8$ & $+0.2$ & $+1.1^{*}$ & $-0.9$ & $+0.5$ \\
 & 3 loops, adaptive & $+2.2$ & $+0.0$ & $+1.0$ & $-0.1$ & $+1.3^{*}$ & $-1.7$ & $+0.1$ \\
\midrule
\multirow{4}{*}{Ouro-2.6B} & all loops, fixed & $+2.5^{*}$ & $+0.8$ & $+0.4$ & $-0.1$ & $+1.6^{*}$ & $-0.9$ & $+0.6$ \\
 & all loops, adaptive & $+2.9^{*}$ & $+0.9$ & $+0.1$ & $-0.4$ & $+2.1^{*}$ & $-1.9$ & $+1.0$ \\
 & 3 loops, fixed & $+3.5^{*}$ & $+0.5$ & $-0.4$ & $-0.2$ & $+1.9^{*}$ & $-0.5$ & $-0.1$ \\
 & 3 loops, adaptive & $+3.6^{*}$ & $+0.7$ & $-0.5$ & $-0.5$ & $+2.1^{*}$ & $-1.7$ & $+0.3$ \\
\midrule
\multirow{4}{*}{Huginn-0125} & all loops, fixed & $+2.2$ & $+0.4$ & $+0.2$ & $-3.2^{*}$ & $+2.3^{*}$ & $-1.2$ & $+0.1$ \\
 & all loops, adaptive & $+1.7$ & $+0.8$ & $+0.6$ & $-2.9^{*}$ & $+2.4^{*}$ & $-0.7$ & $+0.4$ \\
 & 24 loops, fixed & $+2.7$ & $+0.5$ & $+0.3$ & $-2.4^{*}$ & $+2.3^{*}$ & $-0.6$ & $+0.1$ \\
 & 24 loops, adaptive & $+1.3$ & $+1.1$ & $+0.8$ & $-2.1^{*}$ & $+2.4^{*}$ & $-0.4$ & $+0.4$ \\
\midrule
\multirow{4}{*}{Looped Qwen3-4B} & all loops, fixed & $+2.3^{*}$ & $+0.2$ & $+0.4$ & $+0.1$ & $+1.9^{*}$ & $-0.9$ & $+0.5$ \\
 & all loops, adaptive & $+3.7^{*}$ & $-0.5$ & $+0.4$ & $-0.0$ & $+2.9^{*}$ & $-0.6$ & $+0.4$ \\
 & 6 loops, fixed & $+3.0^{*}$ & $+0.9$ & $+0.1$ & $+0.7^{*}$ & $+1.9^{*}$ & $+1.0$ & $+0.2$ \\
 & 6 loops, adaptive & $+3.6^{*}$ & $+0.6$ & $+0.1$ & $+0.7^{*}$ & $+2.8^{*}$ & $+0.1$ & $+0.4$ \\
\midrule
\multirow{4}{*}{Looped Qwen3-8B} & all loops, fixed & $+2.6^{*}$ & $-0.9$ & $+0.3$ & $-0.2$ & $+2.0^{*}$ & $-0.9$ & $+0.3$ \\
 & all loops, adaptive & $+3.8^{*}$ & $-1.7^{*}$ & $+0.3$ & $-0.4$ & $+2.8^{*}$ & $-1.9$ & $-0.4$ \\
 & 6 loops, fixed & $+1.9$ & $-0.2$ & $+0.3$ & $-0.2$ & $+2.0^{*}$ & $+0.2$ & $+0.2$ \\
 & 6 loops, adaptive & $+2.9^{*}$ & $-0.5$ & $+0.1$ & $-0.2$ & $+3.2^{*}$ & $-1.1$ & $+0.6$ \\
\bottomrule
\end{tabular}
\end{table}

%% file: tables/repro.tex
\begin{table}[H]
\centering
\small
\caption{We compare our ARC-C scores (\texttt{acc\_norm}) with those of the LoopCD paper. ARC-C has 1,172 questions, so one question is 0.085 points. Ouro uses 25-shot ARC-C.}
\label{tab:repro}
\begin{tabular}{@{}lrrrrrr@{}}
\toprule
& \multicolumn{2}{c}{Unguided} & \multicolumn{2}{c}{LoopCD fixed} & \multicolumn{2}{c}{LoopCD adaptive} \\
\cmidrule(lr){2-3} \cmidrule(lr){4-5} \cmidrule(l){6-7}
Setting & ours & paper & ours & paper & ours & paper \\
\midrule
Huginn, 32 loops & 37.54 & 37.63 & 39.76 & 39.51 & 39.25 & 39.42 \\
Huginn, 16 loops & 37.37 & 37.63 & 39.76 & 39.76 & 40.44 & 39.33 \\
Ouro-1.4B, 4 loops & 60.32 & 60.41 & 62.29 & 62.29 & 61.43 & 61.69 \\
Ouro-2.6B, 4 loops & 66.47 & 66.21 & 68.94 & 68.60 & 69.37 & 69.71 \\
Looped Qwen3-4B & 63.48 & 62.12 & 65.78 & 62.54 & 67.15 & 64.08 \\
\bottomrule
\end{tabular}
\end{table}

%% file: tables/huginn_full.tex
\begin{table}[H]
\centering
\small
\caption{We give per-benchmark
results for Huginn-0125. The first three rows give values for the full model without LoopCD and with each LoopCD
setting. The other rows give changes relative to the full model without LoopCD, with scores in points and perplexity
in its own units. The best mean among schedules that remove the same computation is in bold.}
\label{tab:huginn-full}
\setlength{\tabcolsep}{3pt}
\begin{tabular}{@{}lrrrrrrrrrr@{}}
\toprule
Schedule & ARC-C & ARC-E & SciQ & MMLU & HellaS. & WinoG. & PIQA & Mean & Wiki & PTB \\
\midrule
Full (value) & 37.54 & 64.23 & 90.30 & 30.90 & 66.72 & 60.54 & 75.52 & 60.82 & 22.83 & 40.74 \\
Full + LoopCD fixed (value) & 39.76 & 64.65 & 90.50 & 27.70 & 69.03 & 59.35 & 75.63 & 60.94 & 30.51 & 59.31 \\
Full + LoopCD adaptive (value) & 39.25 & 65.03 & 90.90 & 27.95 & 69.12 & 59.83 & 75.90 & 61.14 & 27.85 & 53.83 \\
\midrule
Run 24 loops (loops24) & $+0.00$ & $-0.29$ & $+0.00$ & $-0.78$ & $-0.10$ & $+0.39$ & $+0.05$ & $-0.10$ & $-0.00$ & $-0.02$ \\
Run 16 loops (loops16) & $-0.17$ & $-0.04$ & $-0.20$ & $-1.52$ & $-0.52$ & $+0.47$ & $+0.27$ & $-0.24$ & $+0.16$ & $+0.33$ \\
Run 8 loops (loops8) & $-2.65$ & $-5.77$ & $-1.90$ & $-6.62$ & $-5.70$ & $-2.05$ & $-2.23$ & $\mathbf{-3.84}$ & $+3.27$ & $+5.41$ \\
Run 1 loop (loops1) & $-13.91$ & $-30.13$ & $-38.40$ & $-7.03$ & $-36.94$ & $-10.26$ & $-19.21$ & $-22.27$ & $+231.1$ & $+226.5$ \\
Keep odd layers (v1\_odd) & $-15.27$ & $-30.35$ & $-45.00$ & $-7.76$ & $-38.79$ & $-10.66$ & $-20.62$ & $-24.06$ & $+535.9$ & $+795.6$ \\
Keep even layers (v1\_even) & $-12.54$ & $-36.53$ & $-63.20$ & $-6.10$ & $-40.80$ & $-10.18$ & $-22.91$ & $-27.47$ & $+3{,}955$ & $+4{,}702$ \\
Middle block, middle loops (v2) & $-1.96$ & $-4.84$ & $-2.70$ & $-6.87$ & $-6.45$ & $-2.21$ & $-2.29$ & $-3.90$ & $+3.41$ & $+6.28$ \\
Prune layer 2 (v3a) & $-16.55$ & $-24.16$ & $-23.90$ & $-7.81$ & $-35.98$ & $-10.02$ & $-16.87$ & $-19.33$ & $+138.5$ & $+165.5$ \\
Prune layer 3 (v3b) & $-11.35$ & $-25.80$ & $-16.20$ & $-5.24$ & $-29.82$ & $-6.87$ & $-13.60$ & $-15.55$ & $+113.1$ & $+157.2$ \\
Keep first half (v4\_pruned) & $-13.14$ & $-28.83$ & $-48.00$ & $-6.47$ & $-39.00$ & $-9.87$ & $-18.50$ & $-23.40$ & $+510.9$ & $+800.6$ \\
Keep last quarter (v5\_pruned) & $-12.54$ & $-37.79$ & $-64.90$ & $-6.35$ & $-40.56$ & $-10.34$ & $-24.65$ & $-28.16$ & $+9{,}426$ & $+7{,}878$ \\
BI 10\% & $-11.01$ & $-24.45$ & $-16.10$ & $-5.84$ & $-28.79$ & $-7.26$ & $-13.17$ & $-15.23$ & $+85.76$ & $+133.1$ \\
BI 25\% & $-12.88$ & $-25.46$ & $-19.20$ & $-6.51$ & $-31.68$ & $-8.68$ & $-14.25$ & $-16.95$ & $+177.3$ & $+231.8$ \\
BI 50\% & $-15.44$ & $-32.41$ & $-44.60$ & $-6.13$ & $-39.45$ & $-9.39$ & $-21.87$ & $-24.19$ & $+674.0$ & $+1{,}004$ \\
PPL 10\% & $+0.60$ & $+0.08$ & $-0.30$ & $-0.30$ & $-0.11$ & $+0.87$ & $+0.44$ & $\mathbf{+0.18}$ & $+0.01$ & $+0.17$ \\
PPL 25\% & $+0.68$ & $-0.04$ & $-0.20$ & $-0.39$ & $-0.09$ & $+0.00$ & $+0.22$ & $\mathbf{+0.03}$ & $+0.06$ & $+0.18$ \\
PPL 50\% & $+0.09$ & $+0.34$ & $-0.60$ & $-2.09$ & $-0.56$ & $+1.10$ & $+0.27$ & $\mathbf{-0.21}$ & $+0.21$ & $+0.59$ \\
Taylor+ 10\% & $-5.72$ & $-13.30$ & $-17.80$ & $-6.68$ & $-11.38$ & $-2.84$ & $-5.71$ & $-9.06$ & $+29.29$ & $+67.55$ \\
Taylor+ 25\% & $-7.76$ & $-21.59$ & $-25.70$ & $-7.42$ & $-21.17$ & $-6.16$ & $-10.01$ & $-14.26$ & $+48.74$ & $+93.50$ \\
Taylor+ 50\% & $-8.62$ & $-21.30$ & $-25.20$ & $-7.16$ & $-22.72$ & $-5.84$ & $-10.83$ & $-14.52$ & $+54.38$ & $+100.2$ \\
Prune layer 2 in loops 1--8 (v3a\_q1) & $+0.17$ & $-0.25$ & $+0.00$ & $-0.78$ & $+0.00$ & $+1.10$ & $+0.44$ & $\mathbf{+0.10}$ & $-0.00$ & $-0.06$ \\
Prune layer 2 in loops 9--16 (v3a\_q2) & $+0.00$ & $-0.25$ & $-0.40$ & $-2.34$ & $-0.34$ & $+0.08$ & $+0.49$ & $-0.39$ & $+0.14$ & $+0.17$ \\
Prune layer 2 in loops 17--24 (v3a\_q3) & $-2.30$ & $-3.49$ & $-4.00$ & $-6.87$ & $-4.61$ & $-1.10$ & $-2.12$ & $-3.50$ & $+2.44$ & $+4.47$ \\
Prune layer 2 in loops 25--32 (v3a\_q4) & $-16.38$ & $-23.95$ & $-22.90$ & $-7.89$ & $-36.01$ & $-8.92$ & $-16.05$ & $-18.87$ & $+130.2$ & $+155.5$ \\
\bottomrule
\end{tabular}
\end{table}

%% file: tables/appendix_full.tex
\begin{table}[H]
\centering
\scriptsize
\caption{We give per-benchmark results for Ouro-1.4B without LoopCD. The first row gives the full model's values. The other rows give changes relative to the full model, with scores in points and perplexity in its own units. The best mean among schedules that remove the same work is in bold.}
\label{tab:full-ouro14}
\setlength{\tabcolsep}{2.5pt}
\begin{tabular}{@{}lrrrrrrrrrr@{}}
\toprule
Schedule & ARC-C & ARC-E & SciQ & MMLU & HellaS. & WinoG. & PIQA & Mean & Wiki & PTB \\
\midrule
Full (value) & 60.32 & 84.09 & 94.70 & 67.43 & 74.38 & 70.24 & 78.45 & 75.66 & 20.74 & 39.75 \\
\midrule
Run 3 loops (loops3) & $-0.77$ & $+0.04$ & $-0.30$ & $-0.75$ & $-0.50$ & $-0.47$ & $-0.71$ & $\mathbf{-0.49}$ & $+2.38$ & $+6.41$ \\
Run 2 loops (loops2) & $-5.55$ & $-3.24$ & $-21.70$ & $-6.92$ & $-2.93$ & $-4.18$ & $-2.88$ & $\mathbf{-6.77}$ & $+23.34$ & $+81.58$ \\
Run 1 loop (loops1) & $-21.59$ & $-25.76$ & $-42.60$ & $-26.05$ & $-19.12$ & $-15.00$ & $-12.13$ & $\mathbf{-23.18}$ & $+230.7$ & $+496.3$ \\
Keep odd layers (v1\_odd) & $-37.29$ & $-56.06$ & $-70.10$ & $-44.13$ & $-48.06$ & $-20.05$ & $-26.99$ & $-43.24$ & $+44{,}756$ & $+44{,}694$ \\
Keep even layers (v1\_even) & $-34.30$ & $-58.42$ & $-69.30$ & $-42.72$ & $-48.45$ & $-19.10$ & $-27.04$ & $-42.76$ & $+41{,}443$ & $+43{,}174$ \\
Middle block, middle loops (v2) & $-28.75$ & $-21.59$ & $-16.90$ & $-39.75$ & $-30.14$ & $-13.26$ & $-10.45$ & $-22.98$ & $+39.89$ & $+62.42$ \\
Prune middle quarter (v3) & $-29.27$ & $-27.40$ & $-14.40$ & $-41.87$ & $-31.74$ & $-16.10$ & $-9.14$ & $-24.27$ & $+56.57$ & $+110.5$ \\
Keep first half (v4\_pruned) & $-33.02$ & $-54.76$ & $-67.80$ & $-42.75$ & $-45.03$ & $-19.73$ & $-25.52$ & $-41.23$ & $+6{,}949$ & $+8{,}801$ \\
Keep last quarter (v5\_pruned) & $-36.52$ & $-58.42$ & $-70.70$ & $-43.35$ & $-47.69$ & $-22.97$ & $-27.37$ & $-43.86$ & $+107{,}660$ & $+96{,}422$ \\
Prune middle quarter in loop 1 (v3\_loop1) & $-2.73$ & $-0.72$ & $+0.10$ & $-9.82$ & $-9.47$ & $-5.45$ & $+0.00$ & $-4.01$ & $+2.19$ & $+3.54$ \\
Prune middle quarter in loop 2 (v3\_loop2) & $-13.40$ & $-4.12$ & $-0.10$ & $-16.27$ & $-12.79$ & $-8.52$ & $-1.14$ & $-8.05$ & $+2.08$ & $+4.54$ \\
Prune middle quarter in loop 3 (v3\_loop3) & $-5.03$ & $-1.30$ & $-1.20$ & $-7.34$ & $-4.96$ & $-4.18$ & $-0.71$ & $-3.53$ & $+2.28$ & $+4.19$ \\
Prune middle quarter in loop 4 (v3\_loop4) & $-2.47$ & $-2.65$ & $-2.50$ & $-3.96$ & $-2.99$ & $-1.82$ & $-0.92$ & $\mathbf{-2.47}$ & $+8.80$ & $+19.45$ \\
One loop, middle quarter pruned (v3\_loops1) & $-30.97$ & $-44.02$ & $-57.30$ & $-43.33$ & $-38.49$ & $-18.31$ & $-18.17$ & $-35.80$ & $+476.0$ & $+979.4$ \\
BI 10\% & $-9.47$ & $-6.90$ & $-2.50$ & $-9.87$ & $-7.21$ & $-4.18$ & $-2.67$ & $-6.11$ & $+10.34$ & $+17.05$ \\
BI 25\% & $-20.14$ & $-23.57$ & $-16.00$ & $-21.91$ & $-22.06$ & $-8.45$ & $-13.60$ & $-17.96$ & $+79.88$ & $+112.5$ \\
BI 50\% & $-30.72$ & $-45.45$ & $-44.60$ & $-43.69$ & $-30.07$ & $-14.76$ & $-17.95$ & $-32.46$ & $+2{,}305$ & $+4{,}486$ \\
PPL 10\% & $-7.34$ & $-2.90$ & $-1.60$ & $-14.78$ & $-6.82$ & $-4.18$ & $-1.74$ & $\mathbf{-5.62}$ & $+4.29$ & $+7.19$ \\
PPL 25\% & $-26.02$ & $-17.00$ & $-10.40$ & $-41.33$ & $-28.83$ & $-17.21$ & $-6.75$ & $-21.08$ & $+30.21$ & $+46.49$ \\
PPL 50\% & $-36.86$ & $-56.44$ & $-65.70$ & $-42.94$ & $-47.36$ & $-18.78$ & $-25.90$ & $-42.00$ & $+1{,}415$ & $+3{,}499$ \\
Taylor+ 10\% & $-9.64$ & $-4.88$ & $-1.00$ & $-19.46$ & $-15.98$ & $-7.18$ & $-3.48$ & $-8.80$ & $+6.27$ & $+10.02$ \\
Taylor+ 25\% & $-29.01$ & $-19.49$ & $-5.60$ & $-40.02$ & $-33.10$ & $-17.21$ & $-8.60$ & $-21.86$ & $+29.24$ & $+46.22$ \\
Taylor+ 50\% & $-36.26$ & $-56.14$ & $-61.80$ & $-44.53$ & $-48.43$ & $-18.86$ & $-25.35$ & $-41.63$ & $+1{,}806$ & $+1{,}871$ \\
\bottomrule
\end{tabular}
\end{table}

\begin{table}[H]
\centering
\scriptsize
\caption{We give per-benchmark results for Ouro-2.6B without LoopCD. The first row gives the full model's values. The other rows give changes relative to the full model, with scores in points and perplexity in its own units. The best mean among schedules that remove the same work is in bold.}
\label{tab:full-ouro26}
\setlength{\tabcolsep}{2.5pt}
\begin{tabular}{@{}lrrrrrrrrrr@{}}
\toprule
Schedule & ARC-C & ARC-E & SciQ & MMLU & HellaS. & WinoG. & PIQA & Mean & Wiki & PTB \\
\midrule
Full (value) & 66.47 & 88.01 & 94.30 & 74.46 & 79.58 & 77.82 & 79.87 & 80.07 & 19.54 & 35.72 \\
\midrule
Run 3 loops (loops3) & $-1.19$ & $+0.13$ & $-7.10$ & $-0.95$ & $-0.44$ & $-0.47$ & $+0.49$ & $\mathbf{-1.36}$ & $+1.21$ & $+2.81$ \\
Run 2 loops (loops2) & $-4.27$ & $-2.78$ & $-18.20$ & $-6.70$ & $-1.80$ & $-5.76$ & $-2.34$ & $\mathbf{-5.98}$ & $+11.74$ & $+36.57$ \\
Run 1 loop (loops1) & $-19.03$ & $-19.40$ & $-20.90$ & $-22.99$ & $-10.71$ & $-17.13$ & $-8.16$ & $\mathbf{-16.90}$ & $+92.03$ & $+246.5$ \\
Keep odd layers (v1\_odd) & $-42.41$ & $-61.62$ & $-71.20$ & $-49.69$ & $-53.27$ & $-27.39$ & $-30.20$ & $-47.97$ & $+47{,}942$ & $+45{,}543$ \\
Keep even layers (v1\_even) & $-41.55$ & $-60.82$ & $-69.20$ & $-48.44$ & $-52.95$ & $-29.28$ & $-29.82$ & $-47.44$ & $+38{,}582$ & $+45{,}486$ \\
Middle block, middle loops (v2) & $-30.80$ & $-26.30$ & $-9.60$ & $-46.99$ & $-30.95$ & $-21.07$ & $-12.02$ & $-25.39$ & $+168.1$ & $+269.1$ \\
Prune middle quarter (v3) & $-41.30$ & $-55.89$ & $-45.80$ & $-49.02$ & $-50.82$ & $-28.18$ & $-26.06$ & $-42.44$ & $+3{,}693$ & $+3{,}881$ \\
Keep first half (v4\_pruned) & $-38.31$ & $-49.83$ & $-56.40$ & $-47.19$ & $-47.18$ & $-27.15$ & $-23.29$ & $-41.34$ & $+15{,}003$ & $+19{,}319$ \\
Keep last quarter (v5\_pruned) & $-42.15$ & $-61.66$ & $-69.30$ & $-49.72$ & $-53.40$ & $-29.68$ & $-26.88$ & $-47.54$ & $+63{,}999$ & $+63{,}156$ \\
Prune middle quarter in loop 1 (v3\_loop1) & $-2.39$ & $-1.14$ & $-2.10$ & $-17.32$ & $-3.67$ & $-5.68$ & $-1.20$ & $-4.79$ & $+6.21$ & $+6.73$ \\
Prune middle quarter in loop 2 (v3\_loop2) & $-7.42$ & $-3.49$ & $+0.10$ & $-19.65$ & $-8.97$ & $-5.76$ & $-1.96$ & $-6.74$ & $+3.38$ & $+6.98$ \\
Prune middle quarter in loop 3 (v3\_loop3) & $-7.76$ & $-3.79$ & $-2.10$ & $-6.81$ & $-6.30$ & $-5.05$ & $-1.20$ & $-4.72$ & $+3.57$ & $+6.66$ \\
Prune middle quarter in loop 4 (v3\_loop4) & $-8.45$ & $-6.23$ & $-1.40$ & $-2.98$ & $-4.84$ & $-4.50$ & $-2.67$ & $\mathbf{-4.44}$ & $+12.93$ & $+22.70$ \\
One loop, middle quarter pruned (v3\_loops1) & $-37.88$ & $-51.18$ & $-51.60$ & $-48.13$ & $-44.74$ & $-23.20$ & $-23.18$ & $-39.99$ & $+1{,}844$ & $+2{,}157$ \\
BI 10\% & $-5.29$ & $-4.42$ & $-2.50$ & $-7.98$ & $-5.11$ & $-3.47$ & $-2.29$ & $-4.44$ & $+7.99$ & $+13.22$ \\
BI 25\% & $-22.70$ & $-21.93$ & $-12.20$ & $-29.55$ & $-20.94$ & $-7.97$ & $-11.32$ & $-18.09$ & $+62.81$ & $+107.7$ \\
BI 50\% & $-38.48$ & $-51.68$ & $-52.70$ & $-48.48$ & $-43.78$ & $-23.91$ & $-21.98$ & $-40.14$ & $+1{,}703$ & $+3{,}413$ \\
PPL 10\% & $-1.88$ & $-1.35$ & $-0.40$ & $-9.39$ & $-3.88$ & $-5.21$ & $-2.39$ & $\mathbf{-3.50}$ & $+2.05$ & $+4.27$ \\
PPL 25\% & $-30.03$ & $-24.20$ & $-18.30$ & $-41.12$ & $-31.20$ & $-21.63$ & $-12.46$ & $-25.56$ & $+32.18$ & $+65.90$ \\
PPL 50\% & $-42.32$ & $-60.23$ & $-62.40$ & $-50.09$ & $-53.13$ & $-29.20$ & $-28.13$ & $-46.50$ & $+1{,}438$ & $+1{,}940$ \\
Taylor+ 10\% & $-6.66$ & $-5.39$ & $-1.30$ & $-8.25$ & $-5.59$ & $-6.39$ & $-3.70$ & $-5.32$ & $+11.66$ & $+20.94$ \\
Taylor+ 25\% & $-26.28$ & $-20.20$ & $-6.10$ & $-42.27$ & $-23.30$ & $-18.07$ & $-11.92$ & $-21.16$ & $+55.51$ & $+95.45$ \\
Taylor+ 50\% & $-40.36$ & $-60.94$ & $-65.30$ & $-50.33$ & $-52.92$ & $-30.62$ & $-29.00$ & $-47.07$ & $+3{,}960$ & $+5{,}496$ \\
\bottomrule
\end{tabular}
\end{table}

\begin{table}[H]
\centering
\scriptsize
\caption{We give the change in mean score (points) for Ouro-1.4B and Ouro-2.6B without LoopCD, with
fixed LoopCD and with adaptive LoopCD. Each change is relative to the full model with the same setting. The full
models score 75.66 (none), 76.11 (fixed) and 75.68 (adaptive) for Ouro-1.4B, and 80.07, 80.76 and 80.74 for
Ouro-2.6B. A dash means a schedule with one loop, where LoopCD does not apply. With fixed and adaptive LoopCD, the
WikiText-2 perplexity of the full Ouro-1.4B rises from 20.74 to 26.6 and 35.7.}
\label{tab:loopcd-ouro}
\setlength{\tabcolsep}{4pt}
\begin{tabular}{@{}lrrrrrr@{}}
\toprule
& \multicolumn{3}{c}{Ouro-1.4B} & \multicolumn{3}{c}{Ouro-2.6B} \\
\cmidrule(lr){2-4} \cmidrule(l){5-7}
Schedule & None & Fixed & Adaptive & None & Fixed & Adaptive \\
\midrule
Run 3 loops (loops3) & $-0.49$ & $-0.41$ & $-0.12$ & $-1.36$ & $-1.37$ & $-1.47$ \\
Run 2 loops (loops2) & $-6.77$ & $-5.78$ & $-5.17$ & $-5.98$ & $-6.17$ & $-6.26$ \\
Run 1 loop (loops1) & $-23.18$ & -- & -- & $-16.90$ & -- & -- \\
Keep odd layers (v1\_odd) & $-43.24$ & $-43.27$ & $-42.56$ & $-47.97$ & $-48.76$ & $-48.99$ \\
Keep even layers (v1\_even) & $-42.76$ & $-43.40$ & $-43.09$ & $-47.44$ & $-47.73$ & $-47.80$ \\
Middle block, middle loops (v2) & $-22.98$ & $-26.44$ & $-26.91$ & $-25.39$ & $-34.43$ & $-37.92$ \\
Prune middle quarter (v3) & $-24.27$ & $-23.89$ & $-23.38$ & $-42.44$ & $-44.49$ & $-45.23$ \\
Keep first half (v4\_pruned) & $-41.23$ & $-42.58$ & $-42.36$ & $-41.34$ & $-43.64$ & $-45.16$ \\
Keep last quarter (v5\_pruned) & $-43.86$ & $-43.97$ & $-43.69$ & $-47.54$ & $-48.16$ & $-48.13$ \\
Prune middle quarter in loop 1 (v3\_loop1) & $-4.01$ & $-4.30$ & $-3.73$ & $-4.79$ & $-5.12$ & $-4.96$ \\
Prune middle quarter in loop 2 (v3\_loop2) & $-8.05$ & $-8.48$ & $-8.38$ & $-6.74$ & $-7.15$ & $-7.68$ \\
Prune middle quarter in loop 3 (v3\_loop3) & $-3.53$ & $-3.48$ & $-3.40$ & $-4.72$ & $-5.40$ & $-5.13$ \\
Prune middle quarter in loop 4 (v3\_loop4) & $-2.47$ & $-3.08$ & $-3.04$ & $-4.44$ & $-6.46$ & $-7.26$ \\
One loop, middle quarter pruned (v3\_loops1) & $-35.80$ & -- & -- & $-39.99$ & -- & -- \\
BI 10\% & $-6.11$ & $-6.79$ & $-7.10$ & $-4.44$ & $-4.98$ & $-5.16$ \\
BI 25\% & $-17.96$ & $-20.62$ & $-21.07$ & $-18.09$ & $-22.05$ & $-23.60$ \\
BI 50\% & $-32.46$ & $-35.49$ & $-36.33$ & $-40.14$ & $-46.75$ & $-49.18$ \\
PPL 10\% & $-5.62$ & $-5.84$ & $-5.45$ & $-3.50$ & $-3.60$ & $-3.44$ \\
PPL 25\% & $-21.08$ & $-20.91$ & $-20.55$ & $-25.56$ & $-24.68$ & $-24.39$ \\
PPL 50\% & $-42.00$ & $-43.42$ & $-43.27$ & $-46.50$ & $-47.42$ & $-47.09$ \\
Taylor+ 10\% & $-8.80$ & $-9.17$ & $-8.77$ & $-5.32$ & $-6.89$ & $-7.50$ \\
Taylor+ 25\% & $-21.86$ & $-21.43$ & $-20.70$ & $-21.16$ & $-21.81$ & $-21.85$ \\
Taylor+ 50\% & $-41.63$ & $-42.15$ & $-41.56$ & $-47.07$ & $-48.28$ & $-48.21$ \\
\bottomrule
\end{tabular}
\end{table}

\begin{table}[H]
\centering
\scriptsize
\caption{We give per-benchmark results for looped Qwen3-4B without LoopCD. The first row gives the full model's values. The other rows give changes relative to the full model, with scores in points and perplexity in its own units. The best mean among schedules that remove the same work is in bold.}
\label{tab:full-qwen4b-loop}
\setlength{\tabcolsep}{2.5pt}
\begin{tabular}{@{}lrrrrrrrrrr@{}}
\toprule
Schedule & ARC-C & ARC-E & SciQ & MMLU & HellaS. & WinoG. & PIQA & Mean & Wiki & PTB \\
\midrule
Full (value) & 63.48 & 81.23 & 94.70 & 73.29 & 73.88 & 70.88 & 77.58 & 76.43 & 16.95 & 32.16 \\
\midrule
Run 6 loops (loops6) & $-0.60$ & $-1.14$ & $-0.10$ & $-0.75$ & $-0.66$ & $-0.47$ & $+0.11$ & $-0.51$ & $+0.11$ & $+0.20$ \\
Run 4 loops (loops4) & $-3.58$ & $-2.65$ & $-0.20$ & $-2.71$ & $-1.91$ & $-1.58$ & $-0.27$ & $-1.84$ & $+0.44$ & $+0.96$ \\
Run 1 loop (loops1) & $-9.90$ & $-6.65$ & $-2.40$ & $-13.89$ & $-6.91$ & $-6.71$ & $-1.09$ & $-6.79$ & $+1.88$ & $+4.27$ \\
Keep odd layers (v1\_odd) & $-6.91$ & $-5.72$ & $-0.50$ & $-12.45$ & $-4.37$ & $-6.08$ & $-0.11$ & $-5.16$ & $+1.63$ & $+3.68$ \\
Keep even layers (v1\_even) & $-12.46$ & $-9.76$ & $-2.40$ & $-14.61$ & $-6.76$ & $-12.94$ & $-0.71$ & $-8.52$ & $+1.99$ & $+4.81$ \\
Middle block, middle loops (v2) & $-1.96$ & $-1.14$ & $-0.10$ & $-2.39$ & $-0.87$ & $-0.95$ & $+0.27$ & $-1.02$ & $+0.09$ & $+0.51$ \\
Prune layer 2 (v3a) & $-3.16$ & $-3.16$ & $-0.10$ & $-5.06$ & $-2.05$ & $-1.74$ & $+0.22$ & $-2.15$ & $+0.43$ & $+1.03$ \\
Prune layer 3 (v3b) & $-5.89$ & $-0.76$ & $-0.20$ & $-4.68$ & $-1.58$ & $-2.37$ & $+0.22$ & $-2.18$ & $+0.40$ & $+1.69$ \\
Keep first half (v4\_pruned) & $-7.94$ & $-3.49$ & $-0.70$ & $-10.11$ & $-3.66$ & $-3.39$ & $-0.16$ & $-4.21$ & $+1.13$ & $+3.08$ \\
Keep last quarter (v5\_pruned) & $-9.90$ & $-9.72$ & $-2.90$ & $-16.90$ & $-6.33$ & $-10.10$ & $-0.92$ & $-8.11$ & $+1.99$ & $+5.03$ \\
BI 10\% & $+0.00$ & $-0.76$ & $+0.10$ & $+0.03$ & $-0.20$ & $-0.24$ & $+0.65$ & $-0.06$ & $+0.01$ & $-0.02$ \\
BI 25\% & $-0.34$ & $-1.56$ & $-0.10$ & $-0.65$ & $-0.50$ & $-0.47$ & $+0.27$ & $\mathbf{-0.48}$ & $+0.07$ & $+0.09$ \\
BI 50\% & $-3.16$ & $-3.16$ & $-0.30$ & $-2.74$ & $-1.49$ & $-1.74$ & $-0.05$ & $\mathbf{-1.81}$ & $+0.38$ & $+0.80$ \\
PPL 10\% & $+0.09$ & $-0.67$ & $-0.20$ & $-0.53$ & $-0.51$ & $+0.39$ & $+0.44$ & $-0.14$ & $-0.03$ & $+0.09$ \\
PPL 25\% & $-3.16$ & $-3.16$ & $-0.10$ & $-5.06$ & $-2.05$ & $-1.74$ & $+0.22$ & $-2.15$ & $+0.43$ & $+1.03$ \\
PPL 50\% & $-6.31$ & $-6.69$ & $-1.50$ & $-8.87$ & $-3.33$ & $-5.21$ & $-0.16$ & $-4.58$ & $+0.93$ & $+2.29$ \\
Taylor+ 10\% & $+0.34$ & $-0.80$ & $+0.00$ & $-0.14$ & $-0.20$ & $+0.55$ & $+0.27$ & $\mathbf{+0.00}$ & $+0.01$ & $-0.03$ \\
Taylor+ 25\% & $-2.30$ & $-1.64$ & $-0.20$ & $-2.46$ & $-0.69$ & $-0.55$ & $+0.49$ & $-1.05$ & $+0.14$ & $+0.45$ \\
Taylor+ 50\% & $-5.20$ & $-2.65$ & $-0.50$ & $-5.46$ & $-1.95$ & $-3.00$ & $+0.22$ & $-2.65$ & $+0.54$ & $+1.51$ \\
\bottomrule
\end{tabular}
\end{table}

\begin{table}[H]
\centering
\scriptsize
\caption{We give per-benchmark results for looped Qwen3-8B without LoopCD. The first row gives the full model's values. The other rows give changes relative to the full model, with scores in points and perplexity in its own units. The best mean among schedules that remove the same work is in bold.}
\label{tab:full-qwen8b-loop}
\setlength{\tabcolsep}{2.5pt}
\begin{tabular}{@{}lrrrrrrrrrr@{}}
\toprule
Schedule & ARC-C & ARC-E & SciQ & MMLU & HellaS. & WinoG. & PIQA & Mean & Wiki & PTB \\
\midrule
Full (value) & 66.13 & 81.23 & 96.00 & 77.28 & 78.97 & 72.61 & 79.87 & 78.87 & 14.67 & 28.26 \\
\midrule
Run 6 loops (loops6) & $+0.60$ & $-0.38$ & $+0.00$ & $-0.36$ & $-0.49$ & $+0.95$ & $-0.05$ & $\mathbf{+0.04}$ & $+0.08$ & $+0.11$ \\
Run 4 loops (loops4) & $-0.09$ & $-1.01$ & $+0.00$ & $-2.13$ & $-1.63$ & $+0.24$ & $-0.71$ & $-0.76$ & $+0.40$ & $+0.83$ \\
Run 1 loop (loops1) & $-7.42$ & $-4.17$ & $-3.10$ & $-15.21$ & $-7.34$ & $-5.84$ & $-1.41$ & $-6.36$ & $+1.79$ & $+4.37$ \\
Keep odd layers (v1\_odd) & $-7.34$ & $-3.62$ & $-1.10$ & $-13.03$ & $-4.67$ & $-5.45$ & $-1.52$ & $-5.25$ & $+2.01$ & $+10.14$ \\
Keep even layers (v1\_even) & $-17.41$ & $-14.86$ & $-4.10$ & $-19.29$ & $-10.35$ & $-11.29$ & $-4.73$ & $-11.72$ & $+3.45$ & $+7.59$ \\
Middle block, middle loops (v2) & $-1.45$ & $-0.34$ & $-0.40$ & $-1.88$ & $-0.97$ & $+0.55$ & $-0.22$ & $-0.67$ & $+0.14$ & $+0.42$ \\
Prune layer 2 (v3a) & $-0.94$ & $+0.46$ & $-0.10$ & $-5.32$ & $-1.58$ & $-1.34$ & $-0.44$ & $-1.32$ & $+0.47$ & $+1.28$ \\
Prune layer 3 (v3b) & $-4.78$ & $-1.98$ & $-1.00$ & $-5.53$ & $-2.05$ & $-0.63$ & $-1.25$ & $-2.46$ & $+0.58$ & $+2.11$ \\
Keep first half (v4\_pruned) & $-6.74$ & $-2.57$ & $-1.30$ & $-11.21$ & $-4.04$ & $-1.26$ & $-0.65$ & $-3.97$ & $+1.13$ & $+2.84$ \\
Keep last quarter (v5\_pruned) & $-10.92$ & $-4.67$ & $-3.40$ & $-16.85$ & $-8.18$ & $-7.97$ & $-1.36$ & $-7.62$ & $+2.48$ & $+5.01$ \\
BI 10\% & $+1.37$ & $-0.59$ & $+0.10$ & $-0.08$ & $-0.15$ & $-0.24$ & $+0.27$ & $+0.10$ & $+0.03$ & $+0.05$ \\
BI 25\% & $+0.43$ & $-1.22$ & $+0.10$ & $-0.78$ & $-0.40$ & $+0.79$ & $+0.27$ & $-0.12$ & $+0.14$ & $+0.26$ \\
BI 50\% & $+0.34$ & $-1.05$ & $+0.00$ & $-2.22$ & $-1.52$ & $-0.24$ & $-0.11$ & $\mathbf{-0.69}$ & $+0.37$ & $+0.69$ \\
PPL 10\% & $+0.00$ & $+0.63$ & $+0.30$ & $-0.95$ & $-0.41$ & $+1.74$ & $+0.11$ & $+0.20$ & $-0.02$ & $+0.10$ \\
PPL 25\% & $-0.68$ & $+0.55$ & $-0.10$ & $-4.28$ & $-1.49$ & $+1.03$ & $-0.16$ & $-0.74$ & $+0.28$ & $+0.97$ \\
PPL 50\% & $-2.30$ & $+0.51$ & $-0.40$ & $-6.18$ & $-2.49$ & $-0.71$ & $-0.44$ & $-1.72$ & $+0.56$ & $+1.28$ \\
Taylor+ 10\% & $+0.43$ & $+0.34$ & $+0.30$ & $-0.55$ & $+0.02$ & $+1.26$ & $+0.16$ & $\mathbf{+0.28}$ & $+0.00$ & $+0.03$ \\
Taylor+ 25\% & $+0.34$ & $+0.38$ & $+0.20$ & $-1.90$ & $-0.46$ & $+0.79$ & $+0.05$ & $-0.09$ & $+0.17$ & $+0.42$ \\
Taylor+ 50\% & $-1.37$ & $-0.21$ & $-0.30$ & $-5.07$ & $-1.77$ & $-1.34$ & $-0.11$ & $-1.45$ & $+0.61$ & $+1.21$ \\
\bottomrule
\end{tabular}
\end{table}

\begin{table}[H]
\centering
\scriptsize
\caption{We give the change in mean score (points) for looped Qwen3-4B and
looped Qwen3-8B without LoopCD, with fixed LoopCD and with adaptive LoopCD. Each change is relative to the full model
with the same setting. The full models score 76.43 (none), 77.09 (fixed) and 77.33 (adaptive) for looped Qwen3-4B,
and 78.87, 79.32 and 79.23 for looped Qwen3-8B. A dash means a schedule with one loop, where LoopCD does not
apply.}
\label{tab:loopcd-qwen}
\setlength{\tabcolsep}{4pt}
\begin{tabular}{@{}lrrrrrr@{}}
\toprule
& \multicolumn{3}{c}{Looped Qwen3-4B} & \multicolumn{3}{c}{Looped Qwen3-8B} \\
\cmidrule(lr){2-4} \cmidrule(l){5-7}
Schedule & None & Fixed & Adaptive & None & Fixed & Adaptive \\
\midrule
Run 6 loops (loops6) & $-0.51$ & $-0.05$ & $-0.22$ & $+0.04$ & $+0.19$ & $+0.39$ \\
Run 4 loops (loops4) & $-1.84$ & $-1.24$ & $-1.05$ & $-0.76$ & $-0.44$ & $-0.11$ \\
Run 1 loop (loops1) & $-6.79$ & -- & -- & $-6.36$ & -- & -- \\
Keep odd layers (v1\_odd) & $-5.16$ & $-5.81$ & $-6.17$ & $-5.25$ & $-6.16$ & $-6.77$ \\
Keep even layers (v1\_even) & $-8.52$ & $-10.91$ & $-12.20$ & $-11.72$ & $-16.12$ & $-18.21$ \\
Middle block, middle loops (v2) & $-1.02$ & $-0.77$ & $-0.78$ & $-0.67$ & $-0.53$ & $-0.30$ \\
Prune layer 2 (v3a) & $-2.15$ & $-1.77$ & $-2.01$ & $-1.32$ & $-1.25$ & $-1.48$ \\
Prune layer 3 (v3b) & $-2.18$ & $-2.20$ & $-2.54$ & $-2.46$ & $-3.05$ & $-3.26$ \\
Keep first half (v4\_pruned) & $-4.21$ & $-4.32$ & $-4.55$ & $-3.97$ & $-3.89$ & $-3.66$ \\
Keep last quarter (v5\_pruned) & $-8.11$ & $-8.84$ & $-9.25$ & $-7.62$ & $-8.25$ & $-8.74$ \\
BI 10\% & $-0.06$ & $-0.01$ & $+0.01$ & $+0.10$ & $-0.24$ & $-0.16$ \\
BI 25\% & $-0.48$ & $-0.22$ & $-0.34$ & $-0.12$ & $-0.05$ & $-0.19$ \\
BI 50\% & $-1.81$ & $-1.46$ & $-1.38$ & $-0.69$ & $-0.24$ & $-0.10$ \\
PPL 10\% & $-0.14$ & $+0.30$ & $+0.20$ & $+0.20$ & $+0.22$ & $+0.21$ \\
PPL 25\% & $-2.15$ & $-1.77$ & $-2.01$ & $-0.74$ & $-0.77$ & $-0.77$ \\
PPL 50\% & $-4.58$ & $-4.77$ & $-5.07$ & $-1.72$ & $-1.22$ & $-1.09$ \\
Taylor+ 10\% & $+0.00$ & $+0.16$ & $+0.13$ & $+0.28$ & $+0.42$ & $+0.42$ \\
Taylor+ 25\% & $-1.05$ & $-0.87$ & $-1.01$ & $-0.09$ & $+0.10$ & $+0.09$ \\
Taylor+ 50\% & $-2.65$ & $-2.44$ & $-2.30$ & $-1.45$ & $-1.12$ & $-1.04$ \\
\bottomrule
\end{tabular}
\end{table}

\begin{table}[H]
\centering
\scriptsize
\caption{We give per-benchmark results for standard Qwen3-4B without LoopCD. The first row gives the full model's values. The other rows give changes relative to the full model, with scores in points and perplexity in its own units. We remove 2, 5 and 9 of the 36 layers, which matches the share of all layer runs removed in looped Qwen3 (Section~\ref{sec:setup}). The best mean among schedules that remove the same work is in bold.}
\label{tab:full-qwen4b-dense}
\setlength{\tabcolsep}{2.5pt}
\begin{tabular}{@{}lrrrrrrrrrr@{}}
\toprule
Schedule & ARC-C & ARC-E & SciQ & MMLU & HellaS. & WinoG. & PIQA & Mean & Wiki & PTB \\
\midrule
Full (value) & 64.68 & 75.84 & 94.30 & 72.96 & 73.75 & 70.24 & 78.02 & 75.68 & 16.91 & 32.09 \\
\midrule
BI, 2 of 36 layers & $-5.63$ & $-7.24$ & $-1.10$ & $-1.46$ & $-3.00$ & $-0.79$ & $-1.41$ & $-2.95$ & $+5.98$ & $+7.74$ \\
BI, 5 of 36 layers & $-15.36$ & $-14.98$ & $-2.90$ & $-3.38$ & $-9.85$ & $-4.26$ & $-6.80$ & $\mathbf{-8.22}$ & $+29.21$ & $+33.69$ \\
BI, 9 of 36 layers & $-26.88$ & $-32.62$ & $-28.60$ & $-43.86$ & $-22.48$ & $-12.55$ & $-14.53$ & $-25.93$ & $+1{,}304$ & $+2{,}131$ \\
PPL, 2 of 36 layers & $-5.12$ & $-0.13$ & $+0.10$ & $-5.75$ & $-2.67$ & $-1.97$ & $-1.58$ & $\mathbf{-2.45}$ & $+1.23$ & $+2.95$ \\
PPL, 5 of 36 layers & $-15.36$ & $-8.84$ & $-5.00$ & $-25.64$ & $-11.35$ & $-10.66$ & $-3.75$ & $-11.51$ & $+4.58$ & $+9.83$ \\
PPL, 9 of 36 layers & $-20.48$ & $-11.32$ & $-7.90$ & $-42.26$ & $-19.33$ & $-16.97$ & $-6.42$ & $\mathbf{-17.81}$ & $+16.09$ & $+26.81$ \\
Taylor+, 2 of 36 layers & $-8.19$ & $-8.29$ & $-1.10$ & $-0.56$ & $-4.47$ & $-1.42$ & $-4.35$ & $-4.05$ & $+5.39$ & $+6.80$ \\
Taylor+, 5 of 36 layers & $-17.83$ & $-21.00$ & $-17.50$ & $-1.57$ & $-13.82$ & $-4.81$ & $-8.60$ & $-12.16$ & $+32.62$ & $+48.99$ \\
Taylor+, 9 of 36 layers & $-35.15$ & $-42.76$ & $-48.70$ & $-45.52$ & $-34.07$ & $-15.94$ & $-21.60$ & $-34.82$ & $+3{,}007$ & $+2{,}205$ \\
\bottomrule
\end{tabular}
\end{table}

\begin{table}[H]
\centering
\scriptsize
\caption{We give per-benchmark results for standard Qwen3-8B without LoopCD. The first row gives the full model's values. The other rows give changes relative to the full model, with scores in points and perplexity in its own units. We remove 2, 5 and 9 of the 36 layers, which matches the share of all layer runs removed in looped Qwen3 (Section~\ref{sec:setup}). The best mean among schedules that remove the same work is in bold.}
\label{tab:full-qwen8b-dense}
\setlength{\tabcolsep}{2.5pt}
\begin{tabular}{@{}lrrrrrrrrrr@{}}
\toprule
Schedule & ARC-C & ARC-E & SciQ & MMLU & HellaS. & WinoG. & PIQA & Mean & Wiki & PTB \\
\midrule
Full (value) & 67.32 & 80.26 & 96.00 & 76.78 & 78.66 & 72.77 & 79.38 & 78.74 & 14.67 & 28.27 \\
\midrule
BI, 2 of 36 layers & $-3.67$ & $-5.26$ & $-0.90$ & $-0.90$ & $-3.05$ & $-1.82$ & $-1.03$ & $-2.38$ & $+5.47$ & $+6.38$ \\
BI, 5 of 36 layers & $-16.81$ & $-16.08$ & $-3.10$ & $-1.89$ & $-9.63$ & $-6.39$ & $-7.13$ & $\mathbf{-8.72}$ & $+23.05$ & $+25.23$ \\
BI, 9 of 36 layers & $-28.33$ & $-39.44$ & $-31.40$ & $-43.98$ & $-24.15$ & $-17.21$ & $-13.82$ & $-28.33$ & $+3{,}061$ & $+3{,}262$ \\
PPL, 2 of 36 layers & $-3.24$ & $+1.77$ & $+0.00$ & $-5.57$ & $-2.23$ & $-0.47$ & $-0.33$ & $\mathbf{-1.44}$ & $+0.95$ & $+2.54$ \\
PPL, 5 of 36 layers & $-12.97$ & $-6.52$ & $-6.20$ & $-28.53$ & $-10.90$ & $-11.13$ & $-2.29$ & $-11.22$ & $+3.67$ & $+9.35$ \\
PPL, 9 of 36 layers & $-22.44$ & $-11.36$ & $-9.50$ & $-46.97$ & $-20.19$ & $-17.84$ & $-6.58$ & $\mathbf{-19.27}$ & $+14.34$ & $+27.67$ \\
Taylor+, 2 of 36 layers & $-5.03$ & $-4.38$ & $-1.40$ & $-0.61$ & $-3.82$ & $-0.32$ & $-1.14$ & $-2.39$ & $+4.30$ & $+6.33$ \\
Taylor+, 5 of 36 layers & $-17.41$ & $-20.54$ & $-10.10$ & $-3.72$ & $-13.01$ & $-7.97$ & $-9.63$ & $-11.77$ & $+35.96$ & $+49.16$ \\
Taylor+, 9 of 36 layers & $-35.32$ & $-40.95$ & $-39.30$ & $-15.87$ & $-36.61$ & $-19.10$ & $-17.90$ & $-29.29$ & $+442.9$ & $+911.8$ \\
\bottomrule
\end{tabular}
\end{table}